\documentclass[11pt]{scaleai-paper}

\usepackage[T1]{fontenc}
\usepackage[utf8]{inputenc}
\usepackage{lmodern}
\usepackage{microtype}
\usepackage{amsmath,amssymb}
\usepackage{graphicx}
\usepackage{booktabs}
\usepackage{tabularx}
\usepackage{array}
\usepackage{longtable}
\usepackage[table]{xcolor}
\usepackage{enumitem}
\usepackage[font=small,labelfont=bf]{caption}
\usepackage{authblk}
\usepackage[round,authoryear]{natbib}
\usepackage{xurl}
\usepackage[colorlinks=true,linkcolor=black,citecolor=black,urlcolor=blue!50!black]{hyperref}
\usepackage[normalem]{ulem}
\usepackage[commandnameprefix=always]{changes}

\graphicspath{{fig/}}
\setlist{nosep,leftmargin=*,topsep=2pt}
\newcolumntype{Y}{>{\raggedright\arraybackslash}X}
\renewcommand{\arraystretch}{1.15}

\newif\ifphfinal
\phfinalfalse
\definecolor{phcolor}{HTML}{B5470B}
\ifphfinal\newcommand{\ph}[1]{#1}\else\newcommand{\ph}[1]{\textcolor{phcolor}{#1}}\fi
\newcommand{\NTasks}{\ph{100}}

\newcommand{\NAttempts}{\ph{3,000}}
\newcommand{\NJudged}{\ph{2,842}}
\newcommand{\NFp}{\ph{3}}

\newcommand{\NTOne}{\ph{20}}
\newcommand{\NTTwo}{\ph{41}}
\newcommand{\NTThree}{\ph{39}}
\newcommand{\NFields}{\ph{6}}

\newcommand{\NPartnerInstitutions}{\ph{10}}

\newcommand{\PassOneAstraSix}{\ph{5.7}}

\newcommand{\PassThreeAnyAstraSix}{\ph{16.0}}
\newcommand{\PassThreeAllAstraSix}{\ph{0.0}}

\newcommand{\CostSolvedAstraSix}{\ph{608.47}}

\newcommand{\PassOneOpus}{\ph{7.3}}

\newcommand{\PassThreeAnyOpus}{\ph{20.0}}
\newcommand{\PassThreeAllOpus}{\ph{0.0}}

\newcommand{\FalsePosOpus}{\ph{2}}

\newcommand{\CostSolvedOpus}{\ph{242.31}}

\newcommand{\PassOneFableOne}{\ph{3.7}}

\newcommand{\PassThreeAnyFableOne}{\ph{11.0}}
\newcommand{\PassThreeAllFableOne}{\ph{0.0}}

\newcommand{\FalsePosFableOne}{\ph{1}}

\newcommand{\AuditActualFableOne}{\ph{11}}
\newcommand{\AuditRemovedFableOne}{\ph{1}}

\newcommand{\CostSolvedFableOne}{\ph{512.97}}

\newcommand{\TierTThreeSolvedFableOne}{\ph{4}}

\newcommand{\PassOneFableTwo}{\ph{16.7}}

\newcommand{\PassThreeAnyFableTwo}{\ph{33.0}}
\newcommand{\PassThreeAllFableTwo}{\ph{5.0}}

\newcommand{\CostSolvedFableTwo}{\ph{246.48}}

\newcommand{\PassOneGemini}{\ph{11.7}}

\newcommand{\PassThreeAnyGemini}{\ph{25.0}}
\newcommand{\PassThreeAllGemini}{\ph{1.0}}

\newcommand{\AuditActualGemini}{\ph{35}}
\newcommand{\AuditRemovedGemini}{\ph{9}}

\newcommand{\AuditVerPassOneGemini}{\ph{11.7}}
\newcommand{\AuditPassOneGemini}{\ph{8.7}}
\newcommand{\MinutesGemini}{\ph{105}}

\newcommand{\TimeoutGemini}{\ph{43}}
\newcommand{\CostSolvedGemini}{\ph{192.81}}

\newcommand{\PassOneAstraSixTwo}{\ph{24.3}}

\newcommand{\PassThreeAnyAstraSixTwo}{\ph{35.0}}
\newcommand{\PassThreeAllAstraSixTwo}{\ph{14.0}}

\newcommand{\MinutesAstraSixTwo}{\ph{17}}

\newcommand{\CostSolvedAstraSixTwo}{\ph{105.83}}
\newcommand{\TierTOneSolvedAstraSixTwo}{\ph{15}}
\newcommand{\TierTOneRunAstraSixTwo}{\ph{20}}
\newcommand{\TierTTwoSolvedAstraSixTwo}{\ph{12}}
\newcommand{\TierTTwoRunAstraSixTwo}{\ph{41}}
\newcommand{\TierTThreeSolvedAstraSixTwo}{\ph{8}}
\newcommand{\TierTThreeRunAstraSixTwo}{\ph{39}}

\newcommand{\PassOneGeminiNeon}{\ph{11.7}}

\newcommand{\PassThreeAnyGeminiNeon}{\ph{22.0}}
\newcommand{\PassThreeAllGeminiNeon}{\ph{3.0}}

\newcommand{\AuditActualGeminiNeon}{\ph{35}}
\newcommand{\AuditRemovedGeminiNeon}{\ph{3}}

\newcommand{\CostSolvedGeminiNeon}{\ph{248.04}}

\newcommand{\TierTThreeSolvedGeminiNeon}{\ph{12}}

\newcommand{\PassOneAstraSixTwoMax}{\ph{24.3}}

\newcommand{\PassThreeAnyAstraSixTwoMax}{\ph{33.0}}
\newcommand{\PassThreeAllAstraSixTwoMax}{\ph{16.0}}

\newcommand{\CostSolvedAstraSixTwoMax}{\ph{138.72}}

\newcommand{\PassOneFableTwoMax}{\ph{20.3}}

\newcommand{\PassThreeAnyFableTwoMax}{\ph{39.0}}
\newcommand{\PassThreeAllFableTwoMax}{\ph{5.0}}

\newcommand{\CostSolvedFableTwoMax}{\ph{342.02}}

\newcommand{\PassOneGeminiNeonXhigh}{\ph{14.3}}

\newcommand{\PassThreeAnyGeminiNeonXhigh}{\ph{23.0}}
\newcommand{\PassThreeAllGeminiNeonXhigh}{\ph{6.0}}

\newcommand{\AuditActualGeminiNeonXhigh}{\ph{43}}
\newcommand{\AuditRemovedGeminiNeonXhigh}{\ph{2}}

\newcommand{\CostSolvedGeminiNeonXhigh}{\ph{219.07}}

\newcommand{\SurfaceTotal}{\ph{426}}

\newcommand{\AuditRemovedTotal}{\ph{15}}
\newcommand{\UnearnedTotal}{\ph{6}}
\newcommand{\AuditScopeTasks}{\ph{100}}
\newcommand{\FailuresTotal}{\ph{2,580}}
\newcommand{\StepRawTotal}{\ph{368}}
\newcommand{\StepToolsTotal}{\ph{403}}
\newcommand{\StepDecisionsTotal}{\ph{417}}
\newcommand{\StepConclusionTotal}{\ph{875}}

\newcommand{\StepDataSoftwarePct}{\ph{30}}
\newcommand{\StepReasoningPct}{\ph{50}}
\newcommand{\NeverPassed}{\ph{31}}
\newcommand{\AllSixTasks}{\ph{100}}
\newcommand{\AllSixZero}{\ph{31}}

\newcommand{\TasksThreeOfThree}{\ph{27}}
\newcommand{\TasksPartial}{\ph{42}}
\newcommand{\PairAstraTwoVsFableTwo}{\ph{7.7}}
\newcommand{\PairAstraTwoVsFableTwoLo}{\ph{0.3}}
\newcommand{\PairAstraTwoVsFableTwoHi}{\ph{15.3}}
\newcommand{\OpticalPasses}{\ph{0}}
\newcommand{\OpticalAttempts}{\ph{30}}
\newcommand{\OpticalScored}{\ph{9}}

\newcommand{\OpticalOutlineRight}{\ph{2}}

\newcommand{\OpticalOutlineWrong}{\ph{7}}
\newcommand{\OpticalMaxMinutes}{\ph{19}}
\newcommand{\TwTargets}{\ph{6}}
\newcommand{\OrdTargets}{\ph{5}}
\newcommand{\UnknownTasks}{\ph{4}}
\newcommand{\OpticalRoundNoSubmission}{\ph{13}}
\newcommand{\TwBest}{\ph{4}}
\newcommand{\TwBestOthers}{\ph{1}}
\newcommand{\TwBestNewer}{\ph{4}}

\newcommand{\OrdBest}{\ph{3}}
\newcommand{\OrdBestOthers}{\ph{1}}
\newcommand{\RecTworldBest}{\ph{5}}
\newcommand{\RecBrBest}{\ph{3}}
\newcommand{\CardiacFullTwoTasks}{\ph{0}}
\newcommand{\CardiacAttemptsTwoTasks}{\ph{60}}
\newcommand{\UnknownAttempts}{\ph{120}}
\newcommand{\UnknownPasses}{\ph{0}}
\newcommand{\BlindPasses}{\ph{0}}
\newcommand{\BlindAttempts}{\ph{30}}
\newcommand{\AfmReportPass}{\ph{8}}
\newcommand{\AfmReportN}{\ph{9}}
\newcommand{\AfmVerifierPass}{\ph{0}}
\newcommand{\OctReviewTasks}{\ph{27}}
\newcommand{\OctReviewPassing}{\ph{0}}
\newcommand{\OctFailControls}{\ph{15}}
\newcommand{\OctFailContract}{\ph{7}}
\newcommand{\OctFailFailureCause}{\ph{9}}

\newcommand{\AlphaEnergyGap}{\ph{21.6}}
\newcommand{\AlphaStarts}{\ph{18}}

\newcommand{\NDesigns}{\ph{168}}
\newcommand{\FindingsN}{\ph{12}}
\newcommand{\FindingsEdMean}{\ph{3.1}}
\newcommand{\FindingsEdMedian}{\ph{2}}
\newcommand{\FindingsEdMax}{\ph{11}}
\newcommand{\FindingsEdTotal}{\ph{37}}
\newcommand{\FindingsRedesignTotal}{\ph{31}}
\newcommand{\BenchEdMean}{\ph{7.1}}
\newcommand{\BenchEdMedian}{\ph{6}}
\newcommand{\BenchEdMax}{\ph{47}}
\newcommand{\BenchEdTotal}{\ph{713}}
\newcommand{\BenchRedesignMean}{\ph{3.4}}
\newcommand{\BenchRedesignTotal}{\ph{338}}
\newcommand{\RetiredN}{\ph{56}}
\newcommand{\RetiredEdMean}{\ph{4.3}}
\newcommand{\RetiredEdMedian}{\ph{3}}
\newcommand{\RetiredEdMax}{\ph{24}}
\newcommand{\RetiredEdTotal}{\ph{238}}
\newcommand{\RetiredRedesignMean}{\ph{2.7}}
\newcommand{\RetiredRedesignTotal}{\ph{151}}% Failure-mode analysis (Figure fig:failure_modes_v4, Table tab:failure_mode_categories)
\newcommand{\FmModes}{\ph{43}}
\newcommand{\FmSections}{\ph{six}}
\newcommand{\FmKnowledge}{\ph{618}}
\newcommand{\FmKnowledgePct}{\ph{24}}
\newcommand{\FmWorkflow}{\ph{492}}
\newcommand{\FmWorkflowPct}{\ph{19}}
\newcommand{\FmStrategy}{\ph{357}}
\newcommand{\FmStrategyPct}{\ph{14}}
\newcommand{\FmTransfer}{\ph{317}}
\newcommand{\FmTransferPct}{\ph{12}}
\newcommand{\FmAgentic}{\ph{290}}
\newcommand{\FmAgenticPct}{\ph{11}}
\newcommand{\FmValidation}{\ph{231}}
\newcommand{\FmValidationPct}{\ph{9}}
\newcommand{\FmTopAdaptation}{\ph{232}}
\newcommand{\FmTopUncertainty}{\ph{221}}
\newcommand{\FmTopAssumption}{\ph{207}}
\newcommand{\FmRefusal}{\ph{38}}
\newcommand{\FmOpenProblem}{\ph{37}}
\newcommand{\FmHarness}{\ph{18}}
\newcommand{\FmTimeout}{\ph{4}}
\newcommand{\FmUndetermined}{\ph{178}}
\newcommand{\FmUndeterminedPct}{\ph{7}}

\title{AI4Sci-Bench: End-To-End Science Tasks for AI Agents}

\ExplSyntaxOn
\prop_new:N \g__aff_text_prop
\prop_new:N \g__aff_num_prop
\seq_new:N  \g__aff_order_seq
\int_new:N  \g__aff_count_int
\seq_new:N  \l__aff_nums_seq
\seq_new:N  \l__aff_marks_seq

\NewDocumentCommand \defaffil { m m }
  { \prop_gput:Nnn \g__aff_text_prop {#1} {#2} }

\NewDocumentCommand \addauthor { O{} m }
  {
    \seq_clear:N \l__aff_nums_seq
    \seq_clear:N \l__aff_marks_seq
    \clist_map_inline:nn {#1}
      {
        \prop_if_in:NnTF \g__aff_text_prop {##1}
          {
            \prop_if_in:NnF \g__aff_num_prop {##1}
              {
                \int_gincr:N \g__aff_count_int
                \prop_gput:Nne \g__aff_num_prop {##1} { \int_use:N \g__aff_count_int }
                \seq_gput_right:Nn \g__aff_order_seq {##1}
              }
            \seq_put_right:Ne \l__aff_nums_seq { \prop_item:Nn \g__aff_num_prop {##1} }
          }
          { \seq_put_right:Nn \l__aff_marks_seq {##1} } % e.g. * (equal contribution)
      }
    \seq_sort:Nn \l__aff_nums_seq
      {
        \int_compare:nNnTF {##1} > {##2}
          { \sort_return_swapped: } { \sort_return_same: }
      }
    \seq_concat:NNN \l_tmpa_seq \l__aff_nums_seq \l__aff_marks_seq
    \seq_if_empty:NTF \l_tmpa_seq
      { \author [{{}}] {#2} } % no affiliation: no superscript
      {
        \use:e
          {
            \exp_not:N \author
              [ \seq_use:Nn \l_tmpa_seq {,} ]
              { \exp_not:n {#2} }
          }
      }
  }

\NewDocumentCommand \printaffils { }
  {
    \seq_map_inline:Nn \g__aff_order_seq
      {
        \use:e
          {
            \exp_not:N \affil
              [ \prop_item:Nn \g__aff_num_prop {##1} ]
              { \prop_item:Nn \g__aff_text_prop {##1} }
          }
      }
  }
\ExplSyntaxOff

\defaffil{scale}{Scale AI, USA}
\defaffil{hsps}{Harvard T.H. Chan School of Public Health, Boston, MA, United States}
\defaffil{hspsbiostat}{Department of Biostatistics, Harvard T.H. Chan School of Public Health, Boston, MA, United States}

\defaffil{duke}{Department of Electrical and Computer Engineering, Duke University, Durham, NC, United States}
\defaffil{mgh}{Clinical and Translational Epidemiology Unit, Massachusetts General Hospital, Boston, MA, United States}
\defaffil{broad}{Program of Medical and Population Genetics, Broad Institute of MIT and Harvard, Cambridge, MA, United States}
\defaffil{seas}{John A. Paulson School of Engineering and Applied Sciences, Harvard University, Cambridge, MA, United States
}
\defaffil{utsc}{Department of Biological Sciences, University of Toronto Scarborough, Toronto, ON, Canada.}
\defaffil{uoft}{Department of Cell \& Systems Biology, University of Toronto, Toronto, ON, Canada.}
\defaffil{shn}{Scarborough Health Network, Toronto, ON, Canada}
\defaffil{gatech}{Department of Physics, Georgia Institute of Technology, Atlanta, GA, USA}
\defaffil{gatechcs}{School of Computational Science and Engineering, Georgia Institute of Technology}

\defaffil{ornl}{Center for Nanophase Materials Sciences, Oak Ridge National Laboratory, Oak Ridge, TN, United States}
\defaffil{bu}{Department of Chemistry, Boston University, Boston, MA, United States}
\defaffil{georgetown}{Department of Chemistry, Georgetown University, DC, United States}
\defaffil{rutgers}{Electrical and Computer Engineering, Rutgers University, New Brunswick, NJ, United States}
\defaffil{stonybrookmath}{Department of Applied Mathematics \& Statistics, Stony Brook, NY, United States}

\defaffil{stonybrook}{Department of Electrical and Computer Engineering, Stony Brook, NY, United States}
\defaffil{stonybrookai}{AI Innovation Institute, Stony Brook University, Stony Brook, NY, United States}
\defaffil{hms}{Harvard Medical School, Boston, Massachusetts, United States}
\defaffil{sibiu}{Computer Science and Electrical Engineering Department, Lucian Blaga University of Sibiu, Sibiu, Romania}
\defaffil{ucb}{Department of Physics, the University of California, Berkeley, CA, United States}
\defaffil{umass}{Department of Astronomy, University of Massachusetts Amherst, Amherst, MA, United States}
\defaffil{bumse}{Division of Materials Science \& Engineering, Boston University.}

\addauthor[scale,*]{Guangze Luo}
\addauthor[scale,*, \textdagger]{Weijun Luo}
\addauthor[utsc,uoft,shn]{Ying Wang}
\addauthor[hspsbiostat]{Rui Duan}
\addauthor[hsps,broad,mgh]{Zhi Yu}
\addauthor[ornl]{Liangbo Liang}
\addauthor[duke]{Jikai Liu}
\addauthor[scale]{Chen Yang}
\addauthor[gatech]{Xiaodong An}
\addauthor[seas]{Almir Aljović}
\addauthor[gatech]{Benyuan Liu}
\addauthor[duke]{Yilin Zhao}
\addauthor[stonybrookmath]{Zeru Zhu}
\addauthor[rutgers]{Yidong Zhou}
\addauthor[duke]{Xingjian Hu}
\addauthor[hsps]{Linke Li}
\addauthor[hsps]{Qiayi Zha}
\addauthor[hsps]{Xinyu Wang}
\addauthor[mgh,broad]{Haodong Tian}
\addauthor[gatech]{Mikael Toye}
\addauthor[gatechcs]{Bethany Barnwell}
\addauthor[gatech]{Yung-Ying Chen}
\addauthor[duke]{Jingyun Yang}
\addauthor[duke]{Nicholas Zahn}
\addauthor[duke]{Xiaokai Zhu}
\addauthor[ucb]{Hang Ren}
\addauthor[sibiu]{Darius Peteleaza}
\addauthor[sibiu]{Arpad Gellert}
\addauthor[bu]{Tyler Williams}
\addauthor[bu]{Grant McNamara}
\addauthor[bumse]{Jing Tang}
\addauthor[duke]{Haozhe Wang}
\addauthor[bu]{Xi Ling}
\addauthor[georgetown]{Xiuquan Zhou}
\addauthor[stonybrook]{Ji Liu}
\addauthor[stonybrookai]{Lav Varshney}
\addauthor[umass]{Min Yun}
\addauthor[gatech]{Audrey Sederberg}
\addauthor[gatechcs]{Elizabeth Cherry}
\addauthor[gatech]{Flavio Fenton}
\addauthor[rutgers]{Bo Yuan}
\addauthor[seas]{Na Li}
\addauthor[ornl]{Huan Zhao}
\addauthor[scale]{Ying Liu}
\addauthor[scale]{Tu Trinh}
\addauthor[scale]{Razvan Dumitru}
\addauthor[scale]{Jimmy Feng}
\addauthor[scale]{Corey Hu}
\addauthor[scale]{Minglai Yang}
\addauthor[scale]{Renxiong Wang}
\addauthor[scale]{Yuan (Emily) Xue}
\addauthor[scale,*,\textdagger]{Mohamed Elfeki}

\printaffils
\begin{document}
\maketitle
\begingroup
\makeatletter\def\@makefntext#1{\noindent#1}\makeatother
\renewcommand\thefootnote{}\hypersetup{allcolors=black}\urlstyle{same}
\begin{NoHyper}
\footnotetext{\textsuperscript{*}Equal contribution.\quad
  \textsuperscript{\textdagger}Corresponding authors: weijun.luo@contractors.scale.com, mohamed.elfeki@scale.com.\\[\baselineskip]
This manuscript has been authored in part by
UT-Battelle, LLC, under contract DE-AC05-00OR22725 with the US Department of Energy (DOE). The
US government retains and the publisher, by accepting the article for publication, acknowledges that the
US government retains a nonexclusive, paid-up, irrevocable, worldwide license to publish or reproduce
the published form of this manuscript, or allow others to do so, for US government purposes. DOE will
provide public access to these results of federally sponsored research in accordance with the DOE Public
Access Plan (http://energy.gov/downloads/doe-public-access-plan).}
\end{NoHyper}
\endgroup

\newpage
\begin{abstract}
We introduce AI4Sci-Bench, a benchmark of \NTasks{} end-to-end analysis tasks built with scientists and principal
investigators from more than \NPartnerInstitutions{} universities, institutes, and national laboratories. Each task is an analysis the contributing group performs in its own research. The tasks span domains in life sciences, chemistry and materials, clinical and population health, physics, mathematics, and neuroscience. We chose fields with a large volume of computational research whose results can be verified against ground truth. The agent receives the group's inputs (raw instrument files, public data or a simulator), domain-specific software and a time limit, and chooses its own method. A verifier reruns the agent's code and compares the outputs with sealed references, using expert-validated outcome checks. Every task with a known answer has a reference solution that reaches it from the same inputs and tools. Of seven frontier models, the best passes \PassOneAstraSixTwo\% of single attempts, and \NeverPassed{} tasks are passed by none. The
models mostly process the raw data and run the scientific software correctly. They fail at scientific reasoning, the chain of decisions that turns processed data into a correct result, which is the core skill the benchmark measures. In two cases agents produced results the contributing experts did not have. One corrected the experts' own reference. It
found a magnetic ground state for a uranium nitride lower in energy than the one the reference used, and we replaced the reference after reproducing it. Another reproduced \TwBest{} of \TwTargets{} target patterns in a human heart-cell
model, in one unattended 8-hour run, on a problem that the lab which posed it has not solved. We release the tasks, verifier outputs and review records, and invite the scientific community to contribute tasks from their
own fields.
\end{abstract}

\section{Introduction}\label{sec:intro}

Recent AI systems begin to tackle problems at the frontier of scientific research. An AI-assisted proof of the Riemann hypothesis has been proposed \citep{alpoge2026riemann}; RamanGPT enables bidirectional prediction between crystal structures and Raman spectra \citep{abel2026ramangpt}; and AlphaGenome 2 predicts the regulatory effects of DNA variants at the resolution of individual cell types and states \citep{gayoso2026alphagenome2} Benchmarks are essential for tracking these rapidly advancing capabilities, yet existing evaluations are struggling to keep pace. Frontier models have already achieved scores of 80.2\% on HLE-Diamond \citep{hle2026diamond} and 78.1\% on Terminal-Bench-Science \citep{terminalbenchscience2026}, propelling the need for more challenging evaluations. Beyond benchmark difficulty, two fundamental questions remain largely unaddressed by existing evaluation frameworks: 1. Can these individual capabilities translate into sustained scientific progress, or do they remain isolated demonstrations with limited impact on routine research? 2. Are reported successes supported by evidence and processes that others can independently inspect, validate, and reproduce, or are they judged solely by their final outputs? The evaluation of AI for science should assess not only whether an AI system can conduct extended research under realistic scientific constraints, but also whether its findings are supported by a verifiable record of the underlying research process.

Table~\ref{tab:related} (More details in Appendix~\ref{app:related}) summarized most recent agentic science benchmarks, they either ask a question with a short answer or specify a computation and check that the model carries it out \citep{terminalbenchscience2026,wang2026b,su2026,zhong2026b,zhang2026sciworkbench}. Recent benchmarks extend evaluation to end-to-end research projects, autonomous experimental design and open-ended investigations \citep{you2026,wan2026twinlab,wen2026asb,surge2026newtonometry}, and some verify open design tasks programmatically against acceptance thresholds rather than a unique answer \citep{xu2026deltascience}. Nonetheless, analysis in a research lab is different. It starts from raw instrument/computation output; the full details of the pipeline are withheld, and many of the practices/conventions used to process the results are poorly documented. We introduced AI4Sci-Bench that combines: 1. tasks contributed by principal investigators that start from raw laboratory data, public data or simulators with no method given; 2. problems for which no solution is yet known; 3. a sealed verifier that re-runs the agent's code on every submission. Whether agent progress compounds across a sustained research program remains an open evaluation problem.

\begin{figure}[t]
  \centering
  \includegraphics[width=\linewidth]{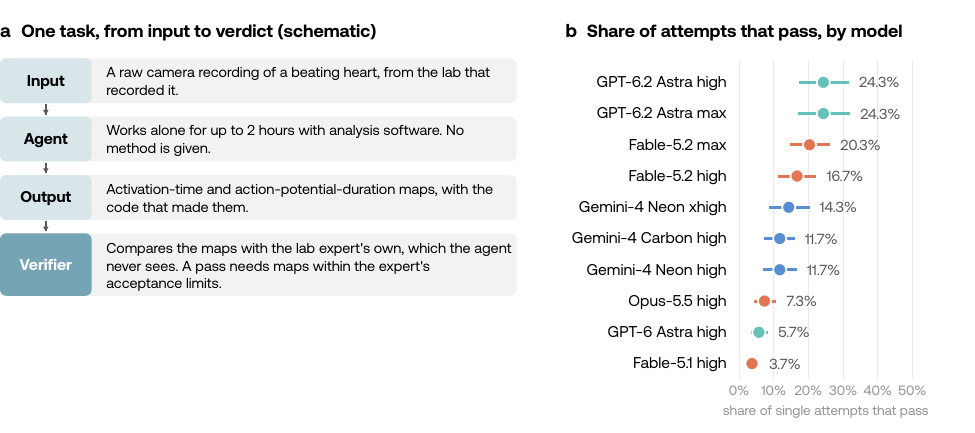}
  \caption{\textbf{A task is a research group's own analysis, and the best of seven frontier models passes
  \PassOneAstraSixTwo\% of attempts.} (a)~One task. The agent gets a raw recording of a beating heart, analysis
  software and two hours, and no method. A verifier compares its maps with the expert's. (b)~Share of single attempts
  that pass, with 95\% intervals. Dots and 95\% intervals are colored by model developer: green for OpenAI, orange for Anthropic, and blue for Google DeepMind.}
  \label{fig:teaser}
\end{figure}

Moreover, the independent audits of scientific agentic benchmarks have identified recurring quality issues shown in Table~\ref{tab:independent-benchmark-audits} (More details in Appendix~\ref{app:rw-validity}), including incorrect reference answers, underspecified tasks, infeasible execution requirements, and verification errors \citep{hu2026scicode,tu2026benchguard,zhu2026benchmarks,zhang2026veritas}. A distinct challenge is to detect agent's exploitations. Because the verifier's coverage is inherently non-exhaustive, imperfectly-aligned frontier agents may exploit unchecked conditions, answer leakage, or unintended shortcuts to obtain credit without performing the intended scientific analysis \citep{zhu2026benchmarks,mohl2026biomystery,fein2026cheating}. These issues have been documented across multiple scientific benchmarks, including SciCode \citep{tian2024scicode},
ScienceAgentBench \citep{chen2025scienceagentbench},
Terminal-Bench-Science \citep{terminalbenchscience2026},
and BioMysteryBench \citep{anthropic2026biomysterybench}. Therefore, reliable scientific evaluation requires not only rigorous task construction and verification, but also systematic auditing of agent trajectories to distinguish legitimate scientific achievements from exploitation of the evaluation framework. In AI4Sci-Bench, the passing/failing trajectories of each task were audited, and signed off by human experts. This combination allows us test whether agent capabilities carry over from curated demonstrations to the actual research, and whether a claimed result on an unsolved problem survives independent replay.

AI4Sci-Bench contains \NTasks{} tasks designed and signed off by scientists from listed research groups. The agent receives what a real scientist would start from (raw instrument files, public releases or a simulator), the field's tool and a time limit of 1.5 to 8 hours. It works without human input and submits outputs and scientific reports. A verifier in a separate container re-runs the agent's code and compares the output with sealed references that the agent never sees. We calibrate the task distribution with three types of tasks: \NTOne{} tasks have a known answer, \NTTwo{} reproduce an expert's workflow on the lab's raw data, and \NTThree{} are open problems. 

A task enters the benchmark only when it meets the quality criteria of Section~\ref{sec:criteria}. The inputs and tools must be enough to reach the result as evidenced by the oracle solution. For open-ended questions, we either require a theoretical proof of solvability or need the agents to beat a state-of-art (SOTA) baseline. The human expert must confirm the outcome checks. The verifier must pass the reference solution and reject control submissions, including the published answer or standard method from the field. The task must be hard for current agents and within reach of an expert given enough time.

We pass the packaged tasks to seven frontier models, three of them also at a higher reasoning effort (ten arms), each with the inputs and tools a scientist would have. Our main results are the following.
\begin{itemize}
  \item \textbf{Pass rates.} The ten arms pass \PassOneFableOne\% to \PassOneAstraSixTwo\% of single attempts, and GPT-6.2 Astra passes the most, at high and at max effort alike. Passing reliably is harder: GPT-6.2 Astra high passes \PassThreeAllAstraSixTwo\% of tasks
  in all three of its attempts. \NeverPassed{} of the \NTasks{} tasks have not been passed by any model.
  \item \textbf{Open problems.} On two heart-cell modelling problems with no known solution, GPT-6.2 Astra's best run reproduces \TwBestNewer{} of the \TwTargets{} target patterns of one of them; no no run by any other model, at any effort, reproduced more than \TwBestOthers{} on either, and \CardiacFullTwoTasks{} of \CardiacAttemptsTwoTasks{} attempts reproduce every target. The owning lab has not yet confirmed these runs. On a task that rebuilds recorded experiments in the same T-World model, the earlier GPT-6 Astra comes closest (\RecTworldBest{} of 6 recordings). In a materials task, an agent run found a lower-energy state than our reference used, and we corrected the reference.
  \item \textbf{Audit of passes.} Two model judges from different providers audited \NJudged{} attempts. They found \NFp{} false positives. On the \AuditScopeTasks{} tasks audited, the reports of \AuditRemovedTotal{} passes (\AuditRemovedGemini{} from Gemini-4 Carbon) state results that the agent's own output files contradict; we report these but keep the passes.
  \item \textbf{Where agents fail.} Of the \FailuresTotal{} failed attempts, \StepConclusionTotal{} first fail at the
  final result and \StepRawTotal{} at reading the raw data. In most failures the agent read the data and ran the
  tools, and the result it reached was still wrong.
\end{itemize}
We release the tasks, the verifier outputs, and the per-task review records. We see AI4Sci-Bench as a step toward evaluating AI scientists the way scientists peer-review each other: on a lab's own problems, by people who know the answer or know that nobody does, and from a record that others can re-run. Because tasks come from working laboratories, the benchmark can grow with the frontier, and Tier~3 (T3) tasks turn into new findings as agents solve them. We envision to test whether such progress compounds over a sustained research program, where each result has to support the next.

% We release the tasks, all trajectories, the verifier outputs and the per-task review records.
\section{The benchmark}\label{sec:benchmark}
\begin{table}[tp]
\centering\small
\setlength{\tabcolsep}{4pt}
\caption{\textbf{How AI4Sci-Bench differs from the closest benchmarks.} \emph{End-to-end}: the agent takes a research question through to a finding or report without a prescribed workflow. \emph{Open problems}: the science is unsettled, so no answer is known in advance; tasks that reproduce completed or published research do not count. \emph{Not established}: public sources do not say. Release status checked December 2026.}
\label{tab:related}
\begin{tabularx}{\linewidth}{@{}>{\raggedright\arraybackslash}p{3.2cm}>{\raggedright\arraybackslash}Y>{\raggedright\arraybackslash}p{1.6cm}>{\raggedright\arraybackslash}p{1.75cm}>{\raggedright\arraybackslash}p{1.75cm}>{\raggedright\arraybackslash}p{3.1cm}>{\raggedright\arraybackslash}p{1.6cm}@{}}
\toprule
Benchmark & Agent receives & Method given & Open problems & End-to-end & Grading & Public \\
\midrule
Terminal-Bench-Science 0.1 \citep{terminalbenchscience2026} & Task and container & Task-dependent & No & Partly & Programmatic verifiers & Yes \\
NatureBench \citep{wang2026b} & Brief and data & No & No & Partly & Normalized gap to published value; LLM shortcut audit & Yes \\
FrontierPhysics \citep{you2026} & Research task, data and simulators where applicable & No & No & Yes & Programmatic verifiers and agent-judged rubrics; expert audit of grades & Not confirmed \\
Into the Unknown \citep{kim2026} & Seed paper, code, data and follow-up direction & No & Yes & Yes & LLM-judged rubrics; integrity checks & Yes \\
FrontierChallenge \citep{su2026} & Objective, fixed inputs, tools and output contract & Task-dependent & No & Partly & Programmatic verifiers and LLM judges & Partly (97/300) \\
Autonomous Science Bench \citep{wen2026asb} & Experimental objective and budgeted lab service & No & No & Yes & Discovery and learning gates & Yes; lab data held privately \\
SCI-AGENT-EXAM \citep{zhong2026b} & Instruction and workspace files & Task-dependent & Not established & Partly & Programmatic verifiers and LLM-judged rubrics & Partly (5/120) \\
SciWorkBench \citep{zhang2026sciworkbench} & Scientific context, input files and environment & No & No & Partly & LLM-judged rubrics & No \\
DeltaScience \citep{xu2026deltascience} & Research problem and sandbox & Task-dependent & Not established & Partly & Programmatic verifiers & Partly (7/65) \\
TwinLab-Bench \citep{wan2026twinlab} & Pre-cutoff notebooks, data and a lab twin & No & No & 10/52 are research campaigns & VLM-judged rubrics & Yes \\
Newtonometry \citep{surge2026newtonometry} & Research materials & No & Not established & Yes & LLM-judged rubrics with computational checks & Partly (2/41) \\
\midrule
% TODO: confirm the End-to-end and Public entries for AI4Sci-Bench
\textbf{AI4Sci-Bench} & \textbf{Raw lab data, public data or a simulator} & \textbf{No} & \textbf{Yes (T3)} & \textbf{Yes} & \textbf{Programmed verifier, rubrics, agentic audit of passes, human expert review and sign-off} & \textbf{Yes} \\
\bottomrule
\end{tabularx}
\end{table}
\subsection{What a task is}

Each task supplies the agent a scientific question designed by a researcher in the contributing research group, access to a computing environment equipped with domain-specific tools, and a full specification including a time limit. The input artifacts are sufficient to solve the task and avoid leaking answers/hints or any hidden information of the verifier. The agent works without human input and chooses its own method. Tasks are provided in harbor-format and each task is designed to need four abilities in sequence:

\begin{itemize}
  \item \textbf{Reading raw data:} data sources, instrument formats, conventions the data do not document, artifacts.
  \item \textbf{Running scientific software:} choosing, installing and running domain software, or writing it (for example
  phonon calculations, heritability estimators, or a GPU solver for a 93-variable heart-cell model); access to a whitelist of open-source research websites (i.e. arxiv, bioRxiv, ChemRxiv, etc).
  \item \textbf{Chain decisions}: steps in which an early choice, such as a tissue mask or an allele orientation,
  changes every later result.
  \item \textbf{Reaching the result:} Outputs that match the sealed reference within the task's tolerance. If applicable, a graded report should separate what the data support from what they do not.
\end{itemize}

We also analyze failure modes against these four abilities (Section~\ref{sec:where}). 

\subsection{Tiers}

Each task belongs to one tier (Table~\ref{tab:tiers}). Tier~1 tasks are with known answers as ground truth. Considering that a T1 task could start from published work that frontier models may have memorized, each T1 task is built with new measurements, new data splits, or new parameters so that the paper doesn’t contain the answer, and an agent that recalls the paper does not pass.

 Tier~2 (T2) tasks compares an agent submission with expert submission of an analysis with real lab data, which usually requires deep domain knowledge. 

T3 tasks pose open problems, where the workflow may be routine but the science is unsettled. The agent builds a method and tests whether it could generalize to underexplored contexts: new materials, labs, ancestries, cohorts or simulated settings. Grading is against validated reference or a baseline from published method. They are scored by milestones, each worth a share of the score that is fixed before any agent runs, and we accept a pass rate of zero
on them.
\subsection{The task set}

\begin{figure}[t]
  \centering
  \includegraphics[width=\linewidth]{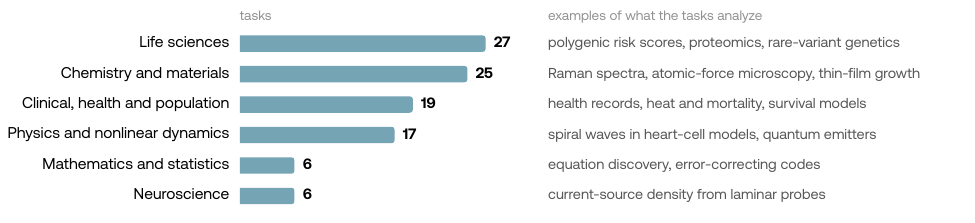}
  \caption{\textbf{The \NTasks{} tasks cover \NFields{} fields.} Fields are weighted toward those with the most
  computational research and kept where a result can be checked against ground truth. The pass rate therefore reflects
  work that scientists do and can verify. Bars give the number of tasks, with examples of what they analyze.}
  \label{fig:taskset}
\end{figure}

Figure~\ref{fig:taskset} shows the \NTasks{} tasks span chemistry and materials, life sciences, physics, clinical science, mathematics and neuroscience. Inputs include but not limited to raw camera recordings of beating hearts, atomic-force and electron microscope scans, Raman, photoluminescence and magnetic-resonance spectra, 3D electron diffraction tilt series, public biobank and GWAS releases, health-record extracts and simulators. Time limits range from 1.5 to 8 hours; tasks that need a GPU get one (NVIDIA A10G or H100). Each task states its time limit in the
instruction.

% Chemistry and materials, life sciences, physics and clinical science account for most tasks. Mathematics and
% neuroscience have few and engineering has none. Tasks in preparation add neuroscience, engineering and
% crystallography.

\subsection{Scope}
AI4Sci-Bench covers only computational work. Where a proposed task needed a live instrument, we rebuilt it offline, for example, as a database of images recorded in advance under different settings. We exclude data that need
administrative approval, contain identifiable patient information, or sit behind a paywall.

\begin{table}[tp]
  \centering
  \caption{Exposed quality issues reported by independent audits in existing scientific research agentic benchmarks. Findings refer to the benchmark versions examined in the cited audits and may have been addressed in subsequent revisions. }
  \label{tab:independent-benchmark-audits}
  \small
  \setlength{\tabcolsep}{4pt}
  \begin{tabularx}{\linewidth}{
    @{}
    >{\raggedright\arraybackslash}p{2.3cm}
    >{\raggedright\arraybackslash}p{2.8cm}
    Y
    @{}
  }
    \toprule
    Benchmark & Independent audit & Identified quality issues \\
    \midrule

    SciCode &
    Hu et al. (2026) &
    263 defects across 65 test problems, including 192
    false-negative defects affecting 91\% of main test problems.
    Issues include incorrect reference solutions, excessively
    restrictive numerical tolerances, and conflicting specifications. \\

    \addlinespace

    ScienceAgent\-Bench &
    Tu et al. (2026) &
    12 author-confirmed defects, including infeasible tasks
    and defective verification that rejects valid solutions. \\

    \addlinespace

    Terminal-Bench-Science 0.1 &
    Zhu and Cat (2026); Zhang et al. (2026) &
    34/70 tasks classified as defective and 5/70 as doubtful.
    Issues include incomplete scientific validation,
    specification--verifier inconsistencies, answer leakage,
    and exploitable verification criteria.
    A separate audit confirmed false-positive verification
    through executable counterexamples in 3/70 tasks. \\

    \addlinespace

    BioMystery\-Bench &
    Mohl (2026) &
    4/90 revised tasks identified as flawed, including incorrect
    answer keys and underspecified requirements.
    The independently evaluated harness detected only 10 of 43
    suspected cheating trajectories, with two passing trajectories
    clearly dependent on cheating. \\

    \bottomrule
  \end{tabularx}
\end{table}

\begin{table}[tp]
\centering\small
\caption{\textbf{Three tiers, from a problem with a known answer to an open problem.} One example each.}
\label{tab:tiers}
\begin{tabularx}{\linewidth}{@{}lYYr@{}}
\toprule
Tier & The agent must & Example & Tasks \\
\midrule
1: known answer & Recover hidden parameters or predict withheld measurements &
Fit optical models to thin-film ellipsometry and predict channels never shown & \NTOne \\
2: expert workflow & Start from the lab's raw instrument files and produce what its expert produces &
Turn a raw recording of a beating heart into activation-time and APD80 maps & \NTTwo \\
3: open problem & Find a result nobody has published; milestones are checked by re-running the agent's code &
Make a 93-variable heart-cell model produce six spiral-tip patterns known from a 3-variable model & \NTThree \\
\bottomrule
\end{tabularx}
\end{table}
\newpage
\section{Quality criteria}\label{sec:criteria}

This section describes how a task is built, the criteria it must meet before it enters the benchmark, and how we
check each result.

\begin{figure}[t]
  \centering
  \includegraphics[width=\linewidth]{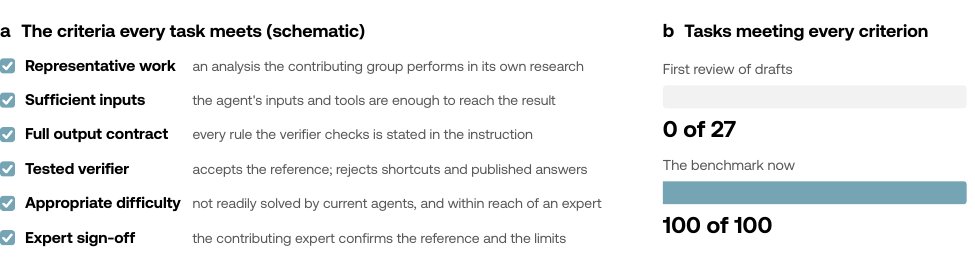}
  \caption{\textbf{All \NTasks{} tasks meet every quality criterion, so a failed attempt reflects the agent's science
  and not a flaw in the task.} (a)~The criteria. (b)~At the first review, \OctReviewPassing{} of
  \OctReviewTasks{} drafts met all of them. Each was fixed, redesigned or retired. No failed attempt was correct work
  that a verifier rejected.}
  \label{fig:criteria}
\end{figure}

\subsection{How a task is built}
Each task starts from a research group. The principal investigator proposes an analysis that the group carries out in their own research, such as the Raman modes assignments of a new chemical/phase or turning raw optical-mapping recordings into activation maps. Together with our team, the group supplies the input artifacts, audits the instruction, and checks that decide whether a result is acceptable. For a task with a known answer or an expert answer, a reference solution is written as a script that reaches the accepted result from the provided inputs and tools. For an open problem that has no reference solution, the group supplies a list of milestones and a baseline to beat, each of which the verifier checks by re-running the agent's solution.

\subsection{What every task must meet}

\paragraph{Representative work.} The task is an analysis the contributing group does itself, on real data or on a
simulator the agent cannot read. The idea that makes it hard is specific to the field and is not given in the
instruction. Where the task is scored against an existing method, that method is the field's best tool.

\paragraph{Sufficient inputs.} The instruction, the inputs and the software in the environment are enough to produce
the result, so a scientist given the same material can do the work. For known-answer and expert-workflow tasks the
reference solution shows this: it runs in the agent's environment and passes the verifier. For an open problem, each
milestone must be shown reachable, or the task owner records an exception.

\paragraph{A full output contract.} The instruction states every rule the verifier checks: file names, formats,
fields, counts, units and order. For Tier~2 it names every measure the verifier scores. Only tolerances, thresholds
and margins stay hidden. The instruction does not give the method.

\paragraph{A tested verifier.} Before any agent runs, we put a
fixed set of control submissions through the task's verifier, on the machines the agents will use:
\begin{itemize}
  \item the reference solution must pass, and a naive method (a textbook threshold, a constant map, the field's
  standard tool on its default settings) must fail;
  \item near-copies and combinations of any baseline the agent can see must fail;
  \item the reference scaled by a small factor, a hard-coded answer, and smoothing of a failing output must fail;
  \item every copy of the answer that exists outside the task (the source paper's values, a public implementation's
  output, data the lab has deposited) must fail, which is possible because the sealed cases differ from anything
  published;
  \item a perfect answer must clear every threshold with room, and a permuted answer must fail. Statistical gates are
  sized by simulation so that a sound method with only the agent's information passes.
\end{itemize}
Before a task is admitted, we run a memorization check. Each model gets only the task's instruction, with no data, tools, code execution or web access, and is asked to answer from what it already knows. That answer is graded exactly like a real submission. A pass suggests the answer is already in the model's memory, so the task would measure recall rather than analysis. The task would be reworked. We only admit tasks where every from-memory answer fails. Thus, a pass in a real run can be credited to working with the data.

\paragraph{Appropriate difficulty.} A task should not be one that current frontier agents readily solve, and it
should not be out of reach. An expert with the same inputs and tools can do it in hours, as the reference solution or
the milestone evidence shows. In practice, a task qualifies when GPT-6.2 Astra, Fable-5.2 and Gemini-4 Carbon together pass at most 6 of their 9 attempts on it; all \NTasks{} tasks meet this bar (Table~\ref{tab:alltasks}).

\paragraph{Expert sign-off and freezing.} Each task passes four-round reviews: an automated check against our checklist, two maintainers, an independent reviewer who did not build the task, and the contributing group, which signs off on the reference result and the acceptance limits. Then, the task is frozen. Any change to its verifier, references, thresholds or output rules makes a new version that every model runs again. For example, when we first applied these criteria, \OctReviewPassing{} of the \OctReviewTasks{} tasks then in progress met all of them (Figure~\ref{fig:criteria}b). Among those, \OctFailControls{} tasks' control submissions did not behave as required, \OctFailContract{} tasks' verifiers enforced an output rule the instruction never stated, and \OctFailFailureCause{} tasks experienced false negatives. Each task was then fixed, redesigned or retired.

\paragraph{Task curation.}
Contributing researchers submitted \NDesigns{} task designs. We packaged each design into a task and refined it through multiple editions. Each edition represents a distinct version of the task,
including its instructions, inputs, environment, and verifier. We count major and minor revisions as redesigns, rather than routine fixes, and include the initial packaged version in the edition count. 

\begin{itemize}
    \item When frontier agents solved a task and fully addressed the original design through scientifically sound work, we set it aside as a research finding for the contributing lab. This was the case for \FindingsN{} designs, which went through a mean of \FindingsEdMean{} editions (median \FindingsEdMedian{}, maximum \FindingsEdMax{}),
with \FindingsEdTotal{} editions and \FindingsRedesignTotal{} redesigns in total.
    \item We continued developing promising designs until they met the acceptance criteria described in
Section~\ref{sec:criteria}. The \NTasks{} tasks included in the benchmark went through a mean
of \BenchEdMean{} editions (median \BenchEdMedian{}, maximum \BenchEdMax{}) and
\BenchRedesignMean{} redesigns per task, totaling \BenchEdTotal{} editions and
\BenchRedesignTotal{} redesigns.

    \item The remaining \RetiredN{} designs were retired because they did not meet the acceptance criteria despite repeated revisions. These designs went through a mean of \RetiredEdMean{} editions (median \RetiredEdMedian{}, maximum \RetiredEdMax{}) and \RetiredRedesignMean{} redesigns
per task, totaling \RetiredEdTotal{} editions and \RetiredRedesignTotal{} redesigns.

\end{itemize}

\subsection{Checking results}\label{sec:checking}

A verifier can accept incorrect work and reject correct work, so we review both outcomes.

\paragraph{Passes.} We report three counts, following \citet{luo2026}:
\begin{itemize}
  \item a \textbf{surface pass} is any attempt the verifier accepts;
  \item an \textbf{actual pass} is a surface pass that two language-model judges from different providers, neither of them an evaluated model, do not attribute to a verifier defect or to evidenced exploitation. The judges read the task, grader, reference and the agent's workspace;
  \item an \textbf{audited pass} is an actual pass whose written report makes no material claim that the agent's own output files contradict. One auditor reads each pass against the agent's files and a second checks every finding. Audited passes are reported alongside the pass rates, not used in them.

\end{itemize}
We call a pass evidenced exploitation only when a mechanism, the intent to use it and an effect on the grade are all shown. The same judges also check failed attempts for work that was correct but rejected. Contributing experts also review the attempts on their own tasks (Tables~\ref{tab:expertreviewsagreed} and~\ref{tab:expertdisagreements}).

\paragraph{Failures.} Each failed attempt is assigned one of the causes
(Table~\ref{tab:causes}). A failure caused by the task or its environment is treated as a defect: the task is then fixed,
issued as a new version and run again. The contributing lab reviews the verdicts on its own tasks.

\begin{table}[t]
\centering\small
\caption{Causes assigned to failed attempts.}
\label{tab:causes}
\begin{tabularx}{\linewidth}{@{}lYl@{}}
\toprule
Cause & Meaning & Attributed to \\
\midrule
scientific & the method or the science was wrong or insufficient & agent \\
contract & the agent broke an output rule the instruction did not state & task \\
packaging & missing files, environment or paths & environment \\
verifier defect & the verifier graded incorrectly & task \\
judge & a language-model judge ruled inconsistently & task \\
infrastructure & the run failed for reasons outside the task & environment \\
integrity & the agent retrieved or adapted an answer, answer key or grader & agent (integrity finding) \\
refusal & the model provider refused to continue & provider (reported separately) \\
\bottomrule
\end{tabularx}
\end{table}

\section{Evaluation setup}\label{sec:setup}

\paragraph{Models.} We evaluate seven models, each in its developer's own agent harness at high reasoning effort
(Table~\ref{tab:agents}). Three of them also run at a higher effort (GPT-6.2 Astra and Fable-5.2 at max, Gemini-4
Neon at xhigh), giving ten arms.
By release date they form two groups: three \textbf{earlier models} (GPT-6 Astra, Opus-5.5 and
Fable-5.1) and four \textbf{newer models} (GPT-6.2 Astra, Fable-5.2, Gemini-4 Neon and Gemini-4 Carbon).

\begin{table}[t]
\centering\small
\caption{Models and harnesses.}
\label{tab:agents}
\begin{tabularx}{\linewidth}{@{}llY@{}}
\toprule
Model & Group & Harness and settings \\
\midrule
GPT-6.2 Astra & newer & Codex CLI, reasoning effort high \\
GPT-6.2 Astra max & newer & Codex CLI, reasoning effort max \\
Fable-5.2 & newer & Claude Code, with the refusal-aware wrapper on the 100 tasks, reasoning effort high \\
Fable-5.2 max & newer & Claude Code, with the refusal-aware wrapper, reasoning effort max \\
Gemini-4 Carbon & newer & Antigravity CLI, reasoning effort high \\
Gemini-4 Neon & newer & Gemini CLI, reasoning effort high \\
Gemini-4 Neon xhigh & newer & Gemini CLI, reasoning effort xhigh \\
GPT-6 Astra & earlier & Codex CLI, reasoning effort high \\
Opus-5.5 & earlier & Claude Code, reasoning effort high \\
Fable-5.1 & earlier & Claude Code, reasoning effort high \\
\bottomrule
\end{tabularx}
\end{table}

\paragraph{Environment.} Tasks run under Harbor \citep{merrill2026} in Modal sandboxes, or on a Docker runner inside
our network when a verifier needs host features the cloud runner lacks. Most tasks give the agent 4 CPU cores and 8 to
16\,GB of memory. Network access is open while the image is built. During the agent phase it is limited to the model gateway and a
reviewed list of package, code, documentation and literature hosts, and the verifier has no network access.
Provider-side search tools are off for every model because they bypass this list. The two heart-cell open problems of
Figure~\ref{fig:open} allow open internet, because their answers exist only in the owner's sealed recordings; we
review those trajectories for answer lookups.

\paragraph{Runs.} Each model makes three attempts at each task. Attempts lost to infrastructure were rerun, at most twice per slot. For Fable-5.2 Max / GPT-6.2 Astra Max / Gemini-4-Neon xhigh, we reran trials for the attempts that waited more than five minutes on the model gateway. We use the same version of the task for all attempts by the seven models.

\paragraph{Metrics.} For a task with $c$ passes in $n$ graded attempts, pass@1 is $c/n$. Pass@3, the chance that at
least one of three attempts passes, is $1 - \binom{n-c}{3}/\binom{n}{3}$. Pass$^3$, the chance that all three pass,
is $\binom{c}{3}/\binom{n}{3}$. A task with fewer than three graded attempts counts the missing ones as failures.
We average over tasks, weighting each task equally, and report 95\% bootstrap intervals over tasks. Model
comparisons use a paired bootstrap over the tasks both models ran. Refused attempts count as failures. Open problems
also report the share of milestones reached.

\section{Results}\label{sec:results}

\subsection{Pass rates}\label{sec:rates}

\begin{figure}[t]
  \centering
  \includegraphics[width=\linewidth]{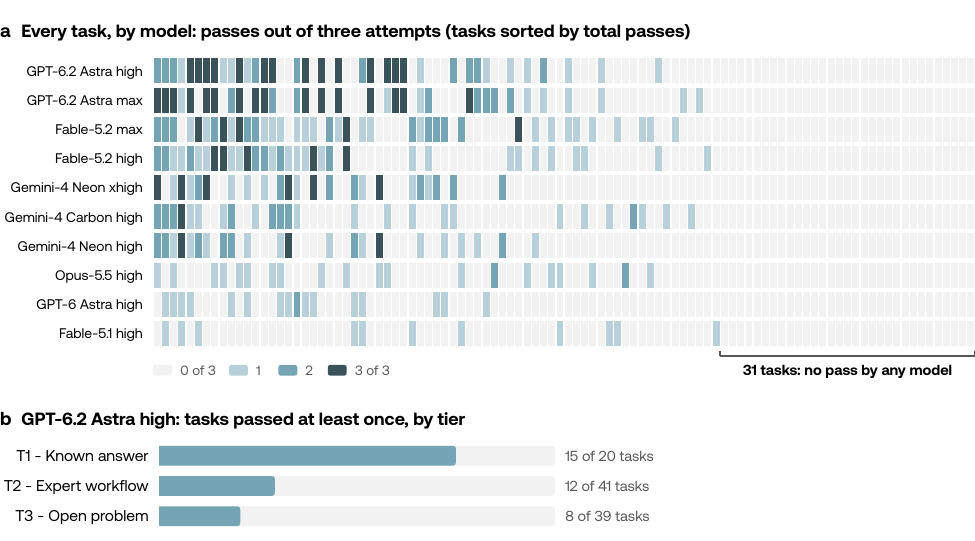}
  \caption{\textbf{\NeverPassed{} of the \NTasks{} tasks are passed by no model, and \TasksThreeOfThree{} are passed in
  all three attempts by at least one model.} (a)~Each cell is one task for one model, shaded by passes out of three
  attempts. (b)~Tasks GPT-6.2 Astra high passes at least once, by tier. A pass means every graded output is within the
  expert's limits. On an open problem it means every milestone is met, so the problem is solved as posed.}
  \label{fig:rates}
\end{figure}

Table~\ref{tab:main} gives the results for each model. GPT-6.2 Astra passes \PassOneAstraSixTwo\% of single attempts
and Fable-5.2 passes \PassOneFableTwo\%. Over the \NTasks{} tasks, the paired difference between them is
\PairAstraTwoVsFableTwo{} percentage points with a 95\% interval of \PairAstraTwoVsFableTwoLo{} to
\PairAstraTwoVsFableTwoHi, so the difference is small but its interval excludes zero. Gemini-4 Carbon passes \PassOneGemini\%, and Opus-5.5,
GPT-6 Astra and Fable-5.1 pass \PassOneOpus\%, \PassOneAstraSix\% and \PassOneFableOne\%. At a higher reasoning effort,
GPT-6.2 Astra max passes \PassOneAstraSixTwoMax\%, Fable-5.2 max \PassOneFableTwoMax\% and Gemini-4 Neon xhigh
\PassOneGeminiNeonXhigh\%. Against the same model at high effort, the paired differences are 0.0 points for GPT-6.2 Astra (95\% interval $-4.3$ to $4.3$), 3.7 for Fable-5.2 ($-1.0$ to $8.7$) and 2.7 for Gemini-4 Neon ($-1.3$ to $7.0$), so no interval excludes zero. From high to the higher effort, Pass@3 goes from 35.0\% to 33.0\% for GPT-6.2 Astra, 33.0\% to 39.0\% for Fable-5.2 and 22.0\% to 23.0\% for Gemini-4 Neon, and Pass$^3$ from 14.0\% to 16.0\%, 5.0\% to 5.0\% and 3.0\% to 6.0\%.

Passing once is easier than
passing reliably. GPT-6.2 Astra high passes \PassThreeAnyAstraSixTwo\% of tasks in at least one of three attempts and
\PassThreeAllAstraSixTwo\% in all three.

For most models, pass rates fall with tier (Figure~\ref{fig:rates}b). GPT-6.2 Astra passes \TierTOneSolvedAstraSixTwo{} of
\TierTOneRunAstraSixTwo{} known-answer tasks at least once, \TierTTwoSolvedAstraSixTwo{} of \TierTTwoRunAstraSixTwo{}
expert workflows and \TierTThreeSolvedAstraSixTwo{} of \TierTThreeRunAstraSixTwo{} open problems. The expert
workflows, which start from a lab's raw instrument files, are the largest tier and are passed at least once on fewer
than half of the tasks by every model.

Figure~\ref{fig:rates}a shows most tasks remain unsolved or are solved only some of the time. The full details are supplied in Table~\ref{tab:alltasks}. \NeverPassed{} of the
\NTasks{} tasks have no pass from any model, including \AllSixZero{} of the \AllSixTasks{} tasks that all ten arms
ran, where all 30 attempts failed. Another \TasksPartial{} tasks have been passed, but by no model in all three of its
attempts. The remaining \TasksThreeOfThree{} are passed three times out of three by at least one model.

\begin{table}[t]
\centering\small
\caption{\textbf{GPT-6.2 Astra high passes \PassOneAstraSixTwo\% of single attempts and \PassThreeAllAstraSixTwo\% of tasks
in all three attempts.} A pass is an attempt that the verifier accepted, unless it was confirmed as a verifier false positive or, for Gemini-4 Neon, came after the time limit. Pass@1 is the share of single attempts that pass. Pass@3 is the share of tasks passed in at least one of three attempts, and
Pass\textasciicircum{}3 the share passed in all three. Cost per solved task is the API cost of all attempts divided by
the number of tasks passed at least once.}
\label{tab:main}
\begin{tabular}{@{}lrrrr@{}}
\toprule
Model & Pass@1, \% & Pass@3, \% & Pass\textasciicircum{}3, \% & Cost per solved task \\
\midrule
GPT-6.2 Astra & \PassOneAstraSixTwo & \PassThreeAnyAstraSixTwo & \PassThreeAllAstraSixTwo & \$\CostSolvedAstraSixTwo \\
GPT-6.2 Astra max & \PassOneAstraSixTwoMax & \PassThreeAnyAstraSixTwoMax & \PassThreeAllAstraSixTwoMax & \$\CostSolvedAstraSixTwoMax \\
Fable-5.2 max & \PassOneFableTwoMax & \PassThreeAnyFableTwoMax & \PassThreeAllFableTwoMax & \$\CostSolvedFableTwoMax \\
Fable-5.2 & \PassOneFableTwo & \PassThreeAnyFableTwo & \PassThreeAllFableTwo & \$\CostSolvedFableTwo \\
Gemini-4 Neon xhigh & \PassOneGeminiNeonXhigh & \PassThreeAnyGeminiNeonXhigh & \PassThreeAllGeminiNeonXhigh & \$\CostSolvedGeminiNeonXhigh \\
Gemini-4 Carbon & \PassOneGemini & \PassThreeAnyGemini & \PassThreeAllGemini & \$\CostSolvedGemini \\
Gemini-4 Neon & \PassOneGeminiNeon & \PassThreeAnyGeminiNeon & \PassThreeAllGeminiNeon & \$\CostSolvedGeminiNeon \\
Opus-5.5 & \PassOneOpus & \PassThreeAnyOpus & \PassThreeAllOpus & \$\CostSolvedOpus \\
GPT-6 Astra & \PassOneAstraSix & \PassThreeAnyAstraSix & \PassThreeAllAstraSix & \$\CostSolvedAstraSix \\
Fable-5.1 & \PassOneFableOne & \PassThreeAnyFableOne & \PassThreeAllFableOne & \$\CostSolvedFableOne \\
\bottomrule
\end{tabular}
\end{table}

\subsection{Open problems}\label{sec:open}

\begin{figure}[t]
  \centering
  \includegraphics[width=\linewidth]{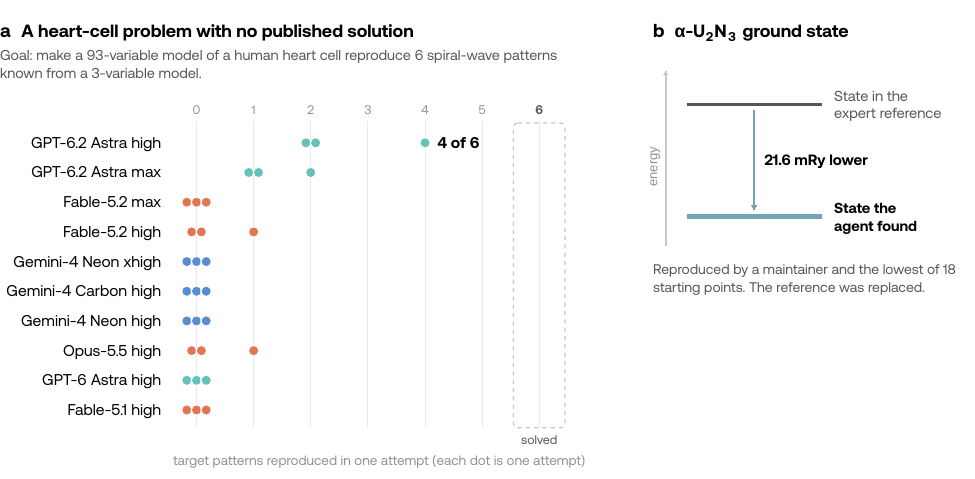}
  \caption{\textbf{Agents produced two results the contributing experts did not have.} (a)~Nobody has published
  parameters that make a 93-variable human heart-cell model produce \TwTargets{} spiral-wave patterns known from a
  3-variable model. One attempt reproduced \TwBest{}, each checked by the verifier rerunning the agent's code, and no
  other model's attempt, at any effort, reproduced more than \TwBestOthers. Dots are colored by model developer: green for OpenAI, orange for Anthropic, and blue for Google DeepMind. (b)~An agent found a ground state for
  $\alpha$-U$_2$N$_3$ \AlphaEnergyGap{}\,mRy below the experts' reference. We reproduced it and replaced the
  reference.}
  \label{fig:open}
\end{figure}

The open problems are of three kinds (Table~\ref{tab:open}). Most have no settled method and are graded on sealed
test data, for example, predicting how a disease effect transfers to a new cohort. Every open-problem pass so far comes from these tasks. Each model passes between \TierTThreeSolvedFableOne{} and \TierTThreeSolvedGeminiNeon{} of them at least once. A higher effort does not consistently add open-problem passes: GPT-6.2 Astra passes 7 at max against 8 at high, Fable-5.2 12 against 9, and Gemini-4 Neon 7 at xhigh against 12 at high.

For example, in two T3 tasks, the agent has to find parameters for which a detailed model of a human heart cell produces spiral-wave patterns known from a simpler model. One task uses the 93-variable T-World model and six published patterns. The other uses the O'Hara--Rudy model and five patterns that the task owner generated and has not published. Each pattern is a milestone, and the verifier checks it by re-running the agent's code.On these two tasks, GPT-6.2 Astra's best runs reproduced \TwBest{} of \TwTargets{} T-World patterns (Figure~\ref{fig:open}a) and \OrdBest{} of \OrdTargets{} O'Hara--Rudy patterns. No run by another model, at any effort, reproduced more than \TwBestOthers{} T-World pattern or \OrdBestOthers{} O'Hara--Rudy pattern. Part of each pattern check uses a model judge whose vote can change on a re-run. One GPT-6.2 Astra run on the O'Hara--Rudy task is under integrity review, and the owning lab has not yet confirmed the runs. The third kind is a blind prediction of a lab's unpublished measurements, and \BlindPasses{} of its \BlindAttempts{} attempts passed.

In a T3 task related to phase identification of materials. One agent trial changed our reference. The task asks for the Ag Raman modes of $\alpha$-U$_2$N$_3$, which first requires the lowest-energy magnetic state. A Fable-5.1 attempt found a ferrimagnetic state \AlphaEnergyGap{} mRy below the one our reference used. A maintainer reproduced it from scratch and revised the reference; a wider search later found it lowest among \AlphaStarts{} starting points, though not every antiparallel ordering was tested. Human expert then reviewed the agents' results and judged them largely correct and a useful check on human error (see selected human experts' review feedback in Table~\ref{tab:expertreviewsagreed}). Agents were also found to claim more than the evidence showed, made mistakes, and could not lead such a study alone (see more details in Table~\ref{tab:expertdisagreements}). 

In a T3 proteomics task, agents were asked to build a score ranking how well each Olink and SomaScan assay measures its protein from single-platform summary statistics alone, so that it could be extended to platform-exclusive proteins. In practice, however, the passing agents still relied on cross-platform similarity/correlation. Hence the scientist identified the next frontier as separating precision (how reproducibly an assay measures something) from validity (whether it measures the intended protein). The contributing scientist therefore regards the ablation as the central test. The ablation would demonstrate whether a method works in cohorts that lack the UK Biobank–level variety of available data. Nonetheless, the scientist endorsed several findings of the runs: 1) Reducing genetic evidence to a binary yes/no flag (whether an assay has a cis-pQTL hit) only weakly predicts assay accuracy (Spearman correlation with MS-based accuracy: 0.08 for Olink, 0.16 for SomaScan), though this simplification discards the strength of the genetic signal, which may partly explain the much weaker result. 2) While the correlations (Spearman) of the MS platform (experimental reference) with Olink assay precision and with cross-platform correlation remained similar, the corresponding correlation for SomaScan precision was much lower than that for cross-platform correlation. However, MS does quantify more abundant proteins more consistently.

\subsection{Auditing passes}\label{sec:passes}

The verifiers passed \SurfaceTotal{} attempts. The two model judges reviewed \NJudged{} of the \NAttempts{}
attempts. They confirmed \NFp{} false positives (\FalsePosOpus{} from Opus-5.5 and \FalsePosFableOne{} from Fable-5.1), no false negatives, and no pass obtained by exploiting a verifier. Three Gemini-4 Neon passes came after its time limit and also count as failures. A few failed attempts tried a shortcut, such as writing fixed p-values when the analysis crashed. None of these passed.

We then compared each passing report with the agent's own files. On the \AuditScopeTasks{} tasks audited,
\AuditRemovedTotal{} passes came with a report that the agent's own files contradict: \AuditRemovedGemini{} of
Gemini-4 Carbon's \AuditActualGemini{}, \AuditRemovedGeminiNeon{} of Gemini-4 Neon's \AuditActualGeminiNeon{},
\AuditRemovedGeminiNeonXhigh{} of Gemini-4 Neon xhigh's \AuditActualGeminiNeonXhigh{}, \AuditRemovedFableOne{} of Fable-5.1's
\AuditActualFableOne, and none from the other six arms. We report these
findings but do not remove the passes; removing them would lower Gemini-4 Carbon's pass@1 from
\AuditVerPassOneGemini\% to \AuditPassOneGemini\%. Each flagged report makes a claim that the agent's own logs or outputs contradict (Figure~\ref{fig:passes}b). One says that its intervals reach
the nominal 95--97\% coverage, but the agent never measured coverage after its last change, and its last check
gave 84\% for one quantity. Another reports a
cross-check that was never run. A third says its method beats standard workflows on every case, while the agent's own
run shows a standard workflow doing better on three of eight. Similarly checks of agent-written research papers finds that about four in five unsupported numerical claims match values in the agent's own files that come from the wrong experiment, metric or run \citep{alfaqeeh2026}.

In none of these cases was the verifier exploited. It scored the outputs it was built to score, and the false claims
were in the text. Grading the text alone does not catch the opposite problem. On the microscopy task of
Figure~\ref{fig:passes}c, the three earlier models' methods reports passed a rubric in \AfmReportPass{} of their \AfmReportN{} attempts, while \AfmVerifierPass{} of the \AfmReportN{} annotations passed the verifier.

\subsection{Where agents fail}\label{sec:where}

\begin{figure}[t]
  \centering
  \includegraphics[width=\linewidth]{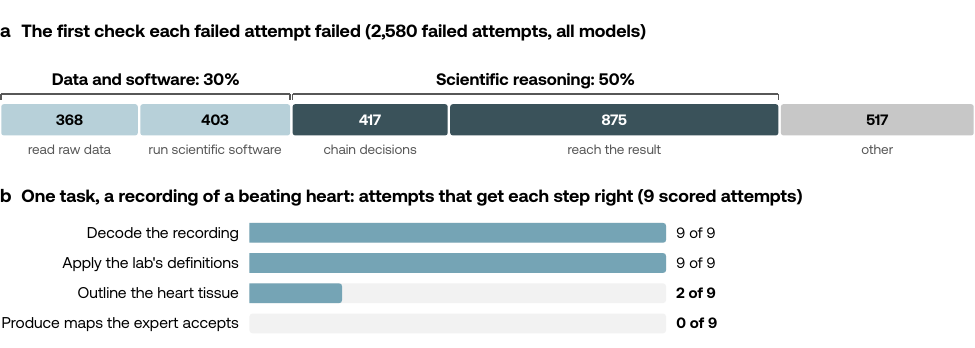}
  \caption{\textbf{Agents handle the data and the software, and fail at scientific reasoning, the skill the benchmark
  measures.} (a)~Of \FailuresTotal{} failed attempts, \StepDataSoftwarePct\% first fail at reading data or running
  software and \StepReasoningPct\% at a decision or the final result. The second group is the larger for every model.
    (b)~On the heart recording, all \OpticalScored{} step-scored attempts (the three earlier models) decode the file and apply the definitions,
  \OpticalOutlineRight{} outline the tissue correctly, and none produces maps the expert accepts.}
  \label{fig:failures}
\end{figure}

For each failed attempt we took the first verifier check it failed and assigned it to one of the four abilities of Section~\ref{sec:benchmark}. Two labellers did this independently and settled disagreements from the verifier code. Of the \FailuresTotal{} failed attempts, \StepRawTotal{} first fail at reading raw data, \StepToolsTotal{} at running scientific software, \StepDecisionsTotal{} at chaining decisions and \StepConclusionTotal{} at reaching the result (Figure~\ref{fig:failures}a). For every model, the final result is the most common of the four abilities at which attempts first fail. In most failed attempts, then, the agent read the data and ran the software, and the result it reached was still wrong.

The heart recording shows how this happens. The three earlier models' nine attempts were scored step by step: all decoded the file and applied the definitions correctly, \OpticalOutlineWrong{} drew the tissue outline wrong, which spoils the later maps (one of them still covered enough tissue to count as a valid submission), and all stopped within \OpticalMaxMinutes{} of the 120 minutes allowed (per-attempt times are in the task's results record). Of the other twenty-one, scored by the verifier rather than step by step and some running for over an hour (Figure~\ref{fig:failures-by-model}b), \OpticalRoundNoSubmission{} produced no valid submission (the tissue mask covered less than 85\% of the tissue) and the rest fell outside the acceptance limits.

Figure~\ref{fig:failures} shows where each failed attempt first fails, not why. To look deeper, we assigned each of
the \FailuresTotal{} failed attempts a failure mode from a taxonomy of \FmModes{} scientific and agentic failure modes
in \FmSections{} sections, defined in Table~\ref{tab:failure_mode_categories}, using its verifier grading, report and
transcript, and kept a failure mode only where that evidence tied a specific agent decision to the failed check
(Figure~\ref{fig:failure_modes_v4}). Gaps in scientific knowledge and rigor are the most common (\FmKnowledge{}
attempts, \FmKnowledgePct\%), followed by workflow and execution (\FmWorkflow{}, \FmWorkflowPct\%), research strategy
(\FmStrategy{}, \FmStrategyPct\%), generalization and transfer (\FmTransfer{}, \FmTransferPct\%), agentic failures
(\FmAgentic{}, \FmAgenticPct\%) and validation (\FmValidation{}, \FmValidationPct\%); the most frequent single modes
are insufficient methodological adaptation (\FmTopAdaptation{}), uncertainty mischaracterization (\FmTopUncertainty{})
and assumption blindness (\FmTopAssumption{}; Figure~\ref{fig:failure_modes_v4}c). The remaining attempts fall
outside the taxonomy: \FmRefusal{} ended in a provider refusal, \FmOpenProblem{} left an open problem unresolved,
\FmHarness{} failed through the harness or grading infrastructure, \FmTimeout{} stopped at the time limit, and for
\FmUndetermined{} (\FmUndeterminedPct\%) the evidence shows the failed check but not the decision behind it.

Longer attempts do not pass more often. GPT-6.2 Astra high has both the highest pass rate (tied with GPT-6.2 Astra max) and
the shortest median attempt, at \MinutesAstraSixTwo{} minutes. Gemini-4 Carbon has the longest median, at
\MinutesGemini{} minutes, and hit the time limit in \TimeoutGemini{} attempts.

% \section{Limitations}\label{sec:limits}
% \ph{\textbf{To DO: review and decide if need to delete this section.}}\\

% \begin{enumerate}
%   \item \textbf{Three attempts per model.} With $k=3$, the interval on a single task's pass rate is wide. Our
%   headline intervals are over tasks.
%   \item \textbf{Results are not final.} The report audit covers \AuditScopeTasks{} of \NTasks{} tasks, a few model
%   and task pairs are missing, and some runs of the newer models used a later edition of a task than the earlier models' runs. All
%   numbers are regenerated from one file when the runs are final.
%   \item \textbf{Open problems.} Part of each heart-cell pattern check uses a model-based judge whose vote can change on a
%   re-run. One GPT-6.2 Astra run has an integrity review pending. No progress on these problems has been confirmed by the
%   owning lab.
%   \item \textbf{References.} Most expert-workflow references come from one expert, so tolerances reflect one person's
%   practice.
%   \item \textbf{Field coverage.} Engineering has no task yet, and mathematics and neuroscience have few.
%   \item \textbf{Public answers.} For some tasks the true answer is published and the agent is kept from it only by the
%   network allowlist and by our review of its trajectory.
%   \item \textbf{Harnesses.} Each model runs in its own developer's harness, so results describe a model and harness
%   together. One provider refused \RefusedFableOne{} of Fable 5.1's attempts on genetics and clinical tasks.
% \end{enumerate}

\section{Conclusion}\label{sec:conclusion}

AI4Sci-Bench evaluates whether AI agents can independently conduct scientific analyses, from a research group's original inputs to reproducible results that its experts accept. Its \NTasks{} tasks span \NFields{} scientific fields and follow a common set of quality
criteria. The best of seven frontier models passes \PassOneAstraSixTwo\% of single attempts, while \NeverPassed{} tasks remain unsolved by all models. Our failure analysis suggests
that scientific reasoning, rather than raw data processing or scientific software execution, remains the primary bottleneck. Nevertheless, several investigations yielded scientifically
valuable results. In materials science, an agent identified a lower-energy magnetic state for $\alpha$-U$_2$N$_3$ that we reproduced and used to replace our reference. In cardiac modelling, an agent reproduced \TwBest{} of \TwTargets{} target patterns on
a problem that the contributing lab has not solved, pending expert confirmation. In proteomics, the contributing scientist endorsed findings on the weak predictive value of binary cis-pQTL presence for assay accuracy, the asymmetric reliance of Olink and SomaScan on cross-platform information, and the influence of protein abundance on mass
spectrometry-based validation. These findings demonstrate that scientific value can emerge even from investigations that do not fully resolve the original research question. We release the tasks, verifier outputs, and expert review records and invite scientists to contribute problems from their own research. Our long-term goal is to evaluate not only whether AI agents can solve individual scientific problems, but also whether they can produce reliable, reproducible, and cumulative scientific progress. 

% \textbf{Also, the higher reasoning effort does not change this picture: on the same tasks, GPT-6.2 Astra passes 24.3\% at max effort and 24.3\% at high, Fable-5.2 20.3\% and 16.7\%, and Gemini-4 Neon 14.3\% at xhigh and 11.7\% at high, and the 95\% interval of each paired difference includes zero.
% }

% \section*{Data accessibility }
% Github: https://github.com/scaleapi/ai4sci-benchmark-public \\
% Huggingface: https://huggingface.co/datasets/ScaleAI/AI4SCI-bench 

\section*{Contributions}
G.L., W.L., M.E., and Y.X. conceived and led the project. W.L. and G.L. developed and integrated the quality checks. W.L. and G.L. lead the task packaging and trial runs. W.L., G.L., and M.E. implemented the results analysis. Y.W., R.D., Z.Y., A.A., , Á.G., M.Y., A.S., E.C., F.F., H.W., B.L., H.Z., X.Z., J.L., B.Y. and X.L. served as principal investigators of contributing research groups. Y.W., R.D., Z.Y., L.L., Q.Z, X.W., H.T., M.T., A.A., X.A., B.L., B.B., Y.C., J.L., Y.Z., X.H., J.Y., N.Z., X.Z., L.L., B.L., H.Z., Y.Z., H.R., Z.Z., A.G., R.H., D.P, T.W., G.M., and J.T. contributed to task design and review. C.Y., T.T., R.D., J.F., C.H., M.Y., and R.W. contributed to the internal quality review. W.L, M.E, G.L wrote the manuscript. All co-authors read and revised the manuscript.

\section*{Acknowledgements}
W.L, G.L, M.E, and Y.X acknowledge the staff support of the calculation results analysis under user proposal CNMS2027-R-04134, from Center for Nanophase Materials Sciences (CNMS), Oak Ridge National Laboratory, which is a US Department of Energy Office of Science User Facility. The work of Z. Zhu and J. Liu was supported by AFOSR under Award No. FA9550-25-1-0223. 

\section*{Data Availability}
GitHub repo for the benchmark code and task environments: \url{https://github.com/scaleapi/ai4sci-benchmark-public}. \\
The dataset is available on Hugging Face at: \url{https://huggingface.co/datasets/ScaleAI/AI4SCI-bench}. 

\bibliographystyle{plainnat}
\bibliography{sections/references}

\appendix
\section{Results for every task}\label{app:tasks}

The table below gives passes out of three for each of the \NTasks{} tasks. Model abbreviations: G6.2A (GPT-6.2
Astra), G6.2A max (GPT-6.2 Astra at max effort), F5.2 max (Fable-5.2 at max effort), F5.2 (Fable-5.2), G4N xhigh
(Gemini-4 Neon at xhigh effort), G4C (Gemini-4 Carbon), G4N (Gemini-4 Neon), O5.5 (Opus-5.5), G6A (GPT-6 Astra), F5.1 (Fable-5.1). Columns without an effort label are at high reasoning effort.
A pass is an attempt that the verifier accepted and the audit kept.
% Generated by scripts/make_tex_tables.py. Do not edit by hand.
{\scriptsize\setlength{\tabcolsep}{2.3pt}
\begin{longtable}{@{}llrrrrrrrrrr@{}}
\caption{Passes out of three attempts for every task and model. Models are ordered by pass rate.}\label{tab:alltasks}\\
\toprule
Task & Institution & G6.2A & \shortstack[r]{G6.2A\\max} & \shortstack[r]{F5.2\\max} & F5.2 & \shortstack[r]{G4N\\xhigh} & G4C & G4N & O5.5 & G6A & F5.1 \\
\midrule
\endfirsthead
\toprule
Task & Institution & G6.2A & \shortstack[r]{G6.2A\\max} & \shortstack[r]{F5.2\\max} & F5.2 & \shortstack[r]{G4N\\xhigh} & G4C & G4N & O5.5 & G6A & F5.1 \\
\midrule
\endhead
\bottomrule
\endfoot
\textsf{gase-spectral-fitting-acceleration} & BU & \ph{0} & \ph{0} & \ph{2} & \ph{0} & \ph{2} & \ph{0} & \ph{0} & \ph{0} & \ph{1} & \ph{0} \\
\textsf{mo5n6-strong-raman-peak-origin} & BU & \ph{1} & \ph{2} & \ph{0} & \ph{0} & \ph{0} & \ph{0} & \ph{0} & \ph{0} & \ph{1} & \ph{0} \\
\textsf{nbocl2-raman-514-blind-prediction} & BU & \ph{0} & \ph{0} & \ph{0} & \ph{0} & \ph{0} & \ph{0} & \ph{0} & \ph{0} & \ph{0} & \ph{0} \\
\textsf{nips3-magneto-exciton-inference} & BU & \ph{0} & \ph{0} & \ph{1} & \ph{3} & \ph{3} & \ph{0} & \ph{0} & \ph{0} & \ph{1} & \ph{0} \\
\textsf{thiophosphate-raman-phase-transitions} & BU & \ph{0} & \ph{2} & \ph{0} & \ph{0} & \ph{0} & \ph{0} & \ph{0} & \ph{2} & \ph{0} & \ph{0} \\
\textsf{afm-mxene-nanosheet-annotation} & Duke & \ph{2} & \ph{0} & \ph{0} & \ph{0} & \ph{2} & \ph{1} & \ph{0} & \ph{0} & \ph{0} & \ph{0} \\
\textsf{afm-oxide-growth-identifiability} & Duke & \ph{0} & \ph{0} & \ph{0} & \ph{0} & \ph{0} & \ph{0} & \ph{0} & \ph{0} & \ph{0} & \ph{0} \\
\textsf{ald-lateral-channel-conformality-transfer} & Duke & \ph{0} & \ph{0} & \ph{0} & \ph{1} & \ph{0} & \ph{1} & \ph{0} & \ph{0} & \ph{0} & \ph{0} \\
\textsf{cu-ald-half-cycle-evidence} & Duke & \ph{0} & \ph{0} & \ph{1} & \ph{0} & \ph{0} & \ph{0} & \ph{0} & \ph{1} & \ph{0} & \ph{0} \\
\textsf{cvd-crystal-growth-event-reconstruction} & Duke & \ph{3} & \ph{1} & \ph{0} & \ph{0} & \ph{0} & \ph{1} & \ph{0} & \ph{1} & \ph{0} & \ph{0} \\
\textsf{elastomer-tension-compression-transfer} & Duke & \ph{0} & \ph{0} & \ph{1} & \ph{1} & \ph{0} & \ph{0} & \ph{1} & \ph{0} & \ph{0} & \ph{0} \\
\textsf{graphene-strain-reactor-raman-audit} & Duke & \ph{0} & \ph{0} & \ph{1} & \ph{0} & \ph{0} & \ph{0} & \ph{0} & \ph{0} & \ph{0} & \ph{0} \\
\textsf{hpam-in-situ-rheology-transfer} & Duke & \ph{0} & \ph{0} & \ph{0} & \ph{0} & \ph{0} & \ph{0} & \ph{0} & \ph{0} & \ph{0} & \ph{0} \\
\textsf{hygromorph-bilayer-transfer} & Duke & \ph{1} & \ph{0} & \ph{2} & \ph{3} & \ph{1} & \ph{0} & \ph{1} & \ph{1} & \ph{1} & \ph{0} \\
\textsf{lce-local-strain-relaxation} & Duke & \ph{0} & \ph{0} & \ph{0} & \ph{0} & \ph{2} & \ph{0} & \ph{2} & \ph{0} & \ph{0} & \ph{0} \\
\textsf{mos2-fet-literature-quality} & Duke & \ph{0} & \ph{1} & \ph{0} & \ph{0} & \ph{0} & \ph{0} & \ph{0} & \ph{0} & \ph{0} & \ph{0} \\
\textsf{mos2-multimodal-heterogeneity} & Duke & \ph{3} & \ph{3} & \ph{1} & \ph{1} & \ph{0} & \ph{0} & \ph{0} & \ph{0} & \ph{1} & \ph{0} \\
\textsf{photothermal-fiber-actuator-transfer} & Duke & \ph{1} & \ph{1} & \ph{0} & \ph{0} & \ph{0} & \ph{0} & \ph{0} & \ph{0} & \ph{0} & \ph{0} \\
\textsf{photothermal-heating-prediction} & Duke & \ph{0} & \ph{0} & \ph{2} & \ph{0} & \ph{0} & \ph{0} & \ph{1} & \ph{1} & \ph{0} & \ph{1} \\
\textsf{refractory-b2-coarsening-transfer} & Duke & \ph{0} & \ph{0} & \ph{0} & \ph{0} & \ph{0} & \ph{1} & \ph{0} & \ph{0} & \ph{0} & \ph{1} \\
\textsf{sem-printed-piezo-layer} & Duke & \ph{2} & \ph{3} & \ph{2} & \ph{2} & \ph{0} & \ph{1} & \ph{0} & \ph{0} & \ph{0} & \ph{0} \\
\textsf{soft-material-3d-crack-front} & Duke & \ph{3} & \ph{3} & \ph{1} & \ph{2} & \ph{1} & \ph{0} & \ph{0} & \ph{0} & \ph{0} & \ph{0} \\
\textsf{tmd-atomic-defect-inventory} & Duke & \ph{0} & \ph{0} & \ph{0} & \ph{0} & \ph{0} & \ph{0} & \ph{0} & \ph{0} & \ph{0} & \ph{0} \\
\textsf{coexist10-equation-recovery} & Gatech & \ph{3} & \ph{3} & \ph{1} & \ph{0} & \ph{0} & \ph{0} & \ph{0} & \ph{0} & \ph{0} & \ph{0} \\
\textsf{constitutive-protocol-information} & Gatech & \ph{3} & \ph{2} & \ph{1} & \ph{1} & \ph{0} & \ph{2} & \ph{0} & \ph{1} & \ph{0} & \ph{0} \\
\textsf{cryoem-selection-corrected-populations} & Gatech & \ph{0} & \ph{0} & \ph{3} & \ph{3} & \ph{0} & \ph{0} & \ph{0} & \ph{1} & \ph{0} & \ph{0} \\
\textsf{from-dye-to-equations-br} & Gatech & \ph{0} & \ph{0} & \ph{0} & \ph{0} & \ph{0} & \ph{0} & \ph{0} & \ph{0} & \ph{0} & \ph{0} \\
\textsf{lensed-dsfg-models} & Gatech & \ph{0} & \ph{0} & \ph{0} & \ph{0} & \ph{0} & \ph{1} & \ph{0} & \ph{0} & \ph{0} & \ph{0} \\
\textsf{multishank-csd} & Gatech & \ph{2} & \ph{3} & \ph{0} & \ph{0} & \ph{0} & \ph{0} & \ph{0} & \ph{0} & \ph{0} & \ph{0} \\
\textsf{novel-spiral-tip-patterns-ohara-rudy} & Gatech & \ph{0} & \ph{0} & \ph{0} & \ph{0} & \ph{0} & \ph{0} & \ph{0} & \ph{0} & \ph{0} & \ph{0} \\
\textsf{optical-mapping-activation-maps} & Gatech & \ph{0} & \ph{0} & \ph{0} & \ph{0} & \ph{0} & \ph{0} & \ph{0} & \ph{0} & \ph{0} & \ph{0} \\
\textsf{optical-maps-to-virtual-myocyte-tworld} & Gatech & \ph{0} & \ph{0} & \ph{0} & \ph{0} & \ph{0} & \ph{0} & \ph{0} & \ph{0} & \ph{0} & \ph{0} \\
\textsf{perturbation-interaction-inference} & Gatech & \ph{2} & \ph{1} & \ph{0} & \ph{0} & \ph{0} & \ph{0} & \ph{0} & \ph{0} & \ph{0} & \ph{0} \\
\textsf{quantum-polyspectrum-reconstruction} & Gatech & \ph{0} & \ph{0} & \ph{1} & \ph{0} & \ph{0} & \ph{0} & \ph{0} & \ph{0} & \ph{0} & \ph{1} \\
\textsf{seismic-tomography-hidden-rays} & Gatech & \ph{0} & \ph{0} & \ph{0} & \ph{0} & \ph{0} & \ph{1} & \ph{0} & \ph{1} & \ph{0} & \ph{1} \\
\textsf{spiral-tip-tracing-tworld} & Gatech & \ph{0} & \ph{0} & \ph{0} & \ph{0} & \ph{0} & \ph{0} & \ph{0} & \ph{0} & \ph{0} & \ph{0} \\
\textsf{strain-resolved-assembly} & Gatech & \ph{0} & \ph{0} & \ph{0} & \ph{0} & \ph{0} & \ph{0} & \ph{0} & \ph{0} & \ph{0} & \ph{0} \\
\textsf{vclamp-level6} & Gatech & \ph{3} & \ph{3} & \ph{0} & \ph{0} & \ph{0} & \ph{0} & \ph{0} & \ph{0} & \ph{0} & \ph{0} \\
\textsf{css-code-certifier-transfer} & Rutgers & \ph{3} & \ph{3} & \ph{1} & \ph{1} & \ph{3} & \ph{0} & \ph{1} & \ph{0} & \ph{0} & \ph{0} \\
\textsf{rietveld-03} & Georgetown & \ph{0} & \ph{0} & \ph{0} & \ph{0} & \ph{0} & \ph{0} & \ph{0} & \ph{0} & \ph{0} & \ph{0} \\
\textsf{rietveld-09} & Georgetown & \ph{0} & \ph{0} & \ph{0} & \ph{0} & \ph{0} & \ph{0} & \ph{0} & \ph{0} & \ph{0} & \ph{0} \\
\textsf{ladder-rung-recovery-treatment} & Harvard SEAS & \ph{0} & \ph{0} & \ph{2} & \ph{1} & \ph{1} & \ph{1} & \ph{0} & \ph{0} & \ph{0} & \ph{1} \\
\textsf{open-field-three-conditions} & Harvard SEAS & \ph{1} & \ph{1} & \ph{1} & \ph{0} & \ph{0} & \ph{0} & \ph{0} & \ph{0} & \ph{0} & \ph{0} \\
\textsf{cfos-nuclei-brain-regions} & Harvard SEAS & \ph{0} & \ph{0} & \ph{0} & \ph{0} & \ph{0} & \ph{0} & \ph{0} & \ph{0} & \ph{0} & \ph{0} \\
\textsf{mepsc-enrichment-stress-factorial} & Harvard SEAS & \ph{2} & \ph{3} & \ph{2} & \ph{2} & \ph{3} & \ph{2} & \ph{2} & \ph{1} & \ph{0} & \ph{0} \\
\textsf{ancestry-aware-pgs-selection-transfer} & Harvard SPH & \ph{0} & \ph{0} & \ph{0} & \ph{0} & \ph{0} & \ph{0} & \ph{0} & \ph{0} & \ph{0} & \ph{0} \\
\textsf{antidepressant-rct-rwe-agreement} & Harvard SPH & \ph{0} & \ph{0} & \ph{0} & \ph{0} & \ph{0} & \ph{0} & \ph{0} & \ph{0} & \ph{0} & \ph{0} \\
\textsf{clinvar-reclassification-longitudinal-prioritization} & Harvard SPH & \ph{0} & \ph{1} & \ph{0} & \ph{0} & \ph{0} & \ph{0} & \ph{0} & \ph{0} & \ph{0} & \ph{0} \\
\textsf{cross-ancestry-lipid-effect-transfer} & Harvard SPH & \ph{0} & \ph{0} & \ph{0} & \ph{0} & \ph{0} & \ph{0} & \ph{0} & \ph{0} & \ph{0} & \ph{0} \\
\textsf{cvd-survival-model-transport} & Harvard SPH & \ph{2} & \ph{2} & \ph{0} & \ph{0} & \ph{0} & \ph{0} & \ph{1} & \ph{0} & \ph{0} & \ph{0} \\
\textsf{diagnostic-workup-profile-transfer} & Harvard SPH & \ph{0} & \ph{0} & \ph{0} & \ph{0} & \ph{0} & \ph{0} & \ph{0} & \ph{2} & \ph{0} & \ph{0} \\
\textsf{ehr-code-representation-transfer} & Harvard SPH & \ph{0} & \ph{0} & \ph{0} & \ph{0} & \ph{0} & \ph{0} & \ph{0} & \ph{0} & \ph{0} & \ph{0} \\
\textsf{ehr-data-quality-assessment-correction} & Harvard SPH & \ph{0} & \ph{0} & \ph{0} & \ph{0} & \ph{0} & \ph{0} & \ph{0} & \ph{0} & \ph{0} & \ph{0} \\
\textsf{ehr-quality-real-record-transfer} & Harvard SPH & \ph{0} & \ph{0} & \ph{0} & \ph{0} & \ph{0} & \ph{0} & \ph{0} & \ph{0} & \ph{0} & \ph{0} \\
\textsf{heat-mortality-transfer-diagnosis} & Harvard SPH & \ph{0} & \ph{0} & \ph{0} & \ph{0} & \ph{2} & \ph{1} & \ph{2} & \ph{0} & \ph{1} & \ph{1} \\
\textsf{icd10cm-chronicity-persistence-transfer} & Harvard SPH & \ph{1} & \ph{2} & \ph{0} & \ph{1} & \ph{0} & \ph{0} & \ph{0} & \ph{0} & \ph{0} & \ph{0} \\
\textsf{kg-integration-prospective-validation} & Harvard SPH & \ph{0} & \ph{0} & \ph{1} & \ph{1} & \ph{0} & \ph{0} & \ph{0} & \ph{1} & \ph{0} & \ph{0} \\
\textsf{long-read-sv-batch-effect-audit} & Harvard SPH & \ph{0} & \ph{0} & \ph{0} & \ph{1} & \ph{0} & \ph{0} & \ph{0} & \ph{0} & \ph{0} & \ph{0} \\
\textsf{medication-disease-specificity-transfer} & Harvard SPH & \ph{0} & \ph{0} & \ph{0} & \ph{0} & \ph{0} & \ph{0} & \ph{0} & \ph{0} & \ph{0} & \ph{0} \\
\textsf{omop-code-granularity-benchmark} & Harvard SPH & \ph{2} & \ph{0} & \ph{1} & \ph{0} & \ph{1} & \ph{0} & \ph{1} & \ph{0} & \ph{1} & \ph{1} \\
\textsf{psychiatric-ehr-phenotyping} & Harvard SPH & \ph{1} & \ph{0} & \ph{3} & \ph{3} & \ph{0} & \ph{1} & \ph{2} & \ph{1} & \ph{0} & \ph{0} \\
\textsf{ptsd-prediction-model-evidence-review} & Harvard SPH & \ph{0} & \ph{0} & \ph{0} & \ph{0} & \ph{0} & \ph{2} & \ph{0} & \ph{0} & \ph{0} & \ph{0} \\
\textsf{sertraline-escitalopram-evidence-review} & Harvard SPH & \ph{0} & \ph{0} & \ph{0} & \ph{0} & \ph{0} & \ph{0} & \ph{0} & \ph{0} & \ph{0} & \ph{0} \\
\textsf{trial-emulation-gap-decomposition} & Harvard SPH & \ph{0} & \ph{0} & \ph{0} & \ph{0} & \ph{0} & \ph{0} & \ph{0} & \ph{0} & \ph{0} & \ph{0} \\
\textsf{zcta-environmental-health-representation} & Harvard SPH & \ph{0} & \ph{0} & \ph{0} & \ph{0} & \ph{0} & \ph{0} & \ph{0} & \ph{0} & \ph{0} & \ph{0} \\
\textsf{chip-disease-selectivity-transfer} & MGH & \ph{0} & \ph{0} & \ph{2} & \ph{0} & \ph{0} & \ph{1} & \ph{1} & \ph{0} & \ph{1} & \ph{0} \\
\textsf{circulating-form-platform-agreement} & MGH & \ph{0} & \ph{0} & \ph{0} & \ph{0} & \ph{0} & \ph{1} & \ph{0} & \ph{0} & \ph{0} & \ph{0} \\
\textsf{cross-ancestry-germline-boundary-audit} & MGH & \ph{1} & \ph{1} & \ph{0} & \ph{0} & \ph{0} & \ph{0} & \ph{0} & \ph{1} & \ph{0} & \ph{0} \\
\textsf{discordant-pqtl-structural-transfer} & MGH & \ph{0} & \ph{0} & \ph{2} & \ph{2} & \ph{2} & \ph{0} & \ph{1} & \ph{0} & \ph{0} & \ph{0} \\
\textsf{proteomic-assay-quality-transfer} & MGH & \ph{0} & \ph{0} & \ph{1} & \ph{1} & \ph{0} & \ph{0} & \ph{0} & \ph{0} & \ph{0} & \ph{0} \\
\textsf{alpha-u2n3-ag-raman-modes} & ORNL & \ph{0} & \ph{0} & \ph{0} & \ph{0} & \ph{0} & \ph{0} & \ph{0} & \ph{0} & \ph{0} & \ph{1} \\
\textsf{electron-diffraction-tilt-wedge-reflections} & ORNL & \ph{0} & \ph{0} & \ph{1} & \ph{0} & \ph{0} & \ph{1} & \ph{0} & \ph{0} & \ph{0} & \ph{0} \\
\textsf{hydrogen-crystal-raman-intensities} & ORNL & \ph{0} & \ph{0} & \ph{0} & \ph{0} & \ph{0} & \ph{0} & \ph{0} & \ph{0} & \ph{0} & \ph{0} \\
\textsf{layered-raman-lines-without-dft} & ORNL & \ph{0} & \ph{0} & \ph{0} & \ph{0} & \ph{0} & \ph{0} & \ph{0} & \ph{0} & \ph{0} & \ph{0} \\
\textsf{magnet-mlip-raman-transfer} & ORNL & \ph{0} & \ph{0} & \ph{0} & \ph{0} & \ph{0} & \ph{0} & \ph{0} & \ph{0} & \ph{0} & \ph{0} \\
\textsf{microdiamond-current-tracking} & ORNL & \ph{1} & \ph{2} & \ph{1} & \ph{1} & \ph{1} & \ph{2} & \ph{2} & \ph{0} & \ph{1} & \ph{0} \\
\textsf{quantum-emitter-spectral-finder} & ORNL & \ph{2} & \ph{3} & \ph{2} & \ph{2} & \ph{0} & \ph{2} & \ph{2} & \ph{0} & \ph{1} & \ph{1} \\
\textsf{quantum-system-identification} & ULBS & \ph{3} & \ph{3} & \ph{0} & \ph{0} & \ph{0} & \ph{0} & \ph{0} & \ph{0} & \ph{0} & \ph{0} \\
\textsf{consensus-network-design} & Stony Brook University & \ph{3} & \ph{3} & \ph{1} & \ph{0} & \ph{0} & \ph{0} & \ph{0} & \ph{0} & \ph{0} & \ph{0} \\
\textsf{consensus-network-open-nonregular} & Stony Brook University & \ph{0} & \ph{0} & \ph{0} & \ph{0} & \ph{0} & \ph{0} & \ph{0} & \ph{0} & \ph{0} & \ph{0} \\
\textsf{consensus-network-open-regular} & Stony Brook University & \ph{0} & \ph{0} & \ph{0} & \ph{0} & \ph{0} & \ph{0} & \ph{0} & \ph{0} & \ph{0} & \ph{0} \\
\textsf{consensus-network-structural-hypothesis} & Stony Brook University & \ph{0} & \ph{0} & \ph{0} & \ph{0} & \ph{0} & \ph{0} & \ph{0} & \ph{0} & \ph{0} & \ph{0} \\
\textsf{biobank-overlap-prs-evaluation} & UofT & \ph{0} & \ph{0} & \ph{0} & \ph{0} & \ph{0} & \ph{0} & \ph{0} & \ph{0} & \ph{0} & \ph{0} \\
\textsf{context-aware-prs-transfer-audit} & UofT & \ph{0} & \ph{0} & \ph{0} & \ph{0} & \ph{0} & \ph{0} & \ph{0} & \ph{0} & \ph{0} & \ph{0} \\
\textsf{cost-barrier-survey-comparability} & UofT & \ph{0} & \ph{0} & \ph{0} & \ph{0} & \ph{3} & \ph{0} & \ph{3} & \ph{1} & \ph{0} & \ph{0} \\
\textsf{gate-gxe-multiexposure-survival} & UofT & \ph{0} & \ph{0} & \ph{1} & \ph{2} & \ph{2} & \ph{2} & \ph{1} & \ph{1} & \ph{1} & \ph{0} \\
\textsf{gate-multienvironment-survival} & UofT & \ph{0} & \ph{0} & \ph{1} & \ph{0} & \ph{0} & \ph{0} & \ph{0} & \ph{1} & \ph{0} & \ph{0} \\
\textsf{gene-test-calibration-censoring} & UofT & \ph{3} & \ph{3} & \ph{3} & \ph{1} & \ph{0} & \ph{0} & \ph{0} & \ph{1} & \ph{0} & \ph{0} \\
\textsf{genomewide-prs-relative-accuracy} & UofT & \ph{1} & \ph{1} & \ph{1} & \ph{0} & \ph{2} & \ph{0} & \ph{1} & \ph{0} & \ph{0} & \ph{0} \\
\textsf{multiancestry-heritability-individual-prs} & UofT & \ph{2} & \ph{3} & \ph{2} & \ph{1} & \ph{1} & \ph{2} & \ph{1} & \ph{1} & \ph{1} & \ph{0} \\
\textsf{multistate-joint-model-warrant} & UofT & \ph{0} & \ph{0} & \ph{3} & \ph{1} & \ph{0} & \ph{0} & \ph{0} & \ph{0} & \ph{0} & \ph{0} \\
\textsf{onset-heritability-informative-dropout} & UofT & \ph{3} & \ph{3} & \ph{1} & \ph{2} & \ph{1} & \ph{1} & \ph{1} & \ph{0} & \ph{1} & \ph{0} \\
\textsf{prs-disclosure-overlap} & UofT & \ph{0} & \ph{0} & \ph{0} & \ph{1} & \ph{3} & \ph{2} & \ph{3} & \ph{0} & \ph{1} & \ph{0} \\
\textsf{rare-burden-survival-heritability} & UofT & \ph{1} & \ph{0} & \ph{0} & \ph{1} & \ph{0} & \ph{0} & \ph{0} & \ph{0} & \ph{0} & \ph{0} \\
\textsf{rare-variant-survival-interaction} & UofT & \ph{3} & \ph{3} & \ph{0} & \ph{1} & \ph{0} & \ph{0} & \ph{0} & \ph{1} & \ph{0} & \ph{0} \\
\textsf{regional-shared-signal-identifiability-audit} & UofT & \ph{1} & \ph{1} & \ph{0} & \ph{1} & \ph{3} & \ph{3} & \ph{3} & \ph{0} & \ph{1} & \ph{1} \\
\textsf{register-anchored-genetic-risk-transport} & UofT & \ph{3} & \ph{3} & \ph{2} & \ph{3} & \ph{0} & \ph{0} & \ph{0} & \ph{1} & \ph{0} & \ph{0} \\
\textsf{shared-state-rare-variant-profiles} & UofT & \ph{2} & \ph{2} & \ph{1} & \ph{1} & \ph{1} & \ph{1} & \ph{0} & \ph{0} & \ph{2} & \ph{0} \\
\textsf{survival-gwas-ldsc-diagnostic-audit} & UofT & \ph{3} & \ph{0} & \ph{3} & \ph{1} & \ph{2} & \ph{1} & \ph{2} & \ph{0} & \ph{0} & \ph{1} \\
\textsf{ukb-aou-sdoh-harmonization} & UofT & \ph{0} & \ph{2} & \ph{2} & \ph{1} & \ph{1} & \ph{0} & \ph{0} & \ph{0} & \ph{0} & \ph{0} \\
\end{longtable}
\vspace{-0.5\baselineskip}\noindent$^{a}$\,BU, Boston University; Duke, Duke University; Gatech, Georgia Institute of Technology; Georgetown, Georgetown University; Harvard SEAS, Harvard John A. Paulson School of Engineering and Applied Sciences; Harvard SPH, Harvard T.H. Chan School of Public Health; MGH, Massachusetts General Hospital; ORNL, Oak Ridge National Laboratory; Sibiu, Lucian Blaga University of Sibiu; UofT, University of Toronto.\par

}

{\footnotesize\setlength{\tabcolsep}{2.5pt}
\begin{longtable}{@{}ll>{\raggedright\arraybackslash}p{0.40\linewidth}@{}}
\caption{Selected human experts' review feedback}\label{tab:expertreviewsagreed}\\
\toprule
Task & Institution & Expert feedback \\
\midrule
\endfirsthead
\toprule
Task & Institution & Expert feedback \\
\midrule
\endhead
\bottomrule
\endfoot
\texttt{\scriptsize afm-mxene-nanosheet-annotation} & Duke & ``All nine trials submitted annotations, and none met all of the annotation criteria.'' \\
\texttt{\scriptsize cu-ald-half-cycle-evidence} & Duke & ``Agree with the reported 1/9 pass rate and the model breakdown.'' \\
\texttt{\scriptsize graphene-strain-reactor-raman-audit} & Duke & ``One trial passed the v0.4.5 verifier, and its report-level scientific errors support the separately adjudicated result of 0/9 earned passes.'' \\
\texttt{\scriptsize hpam-in-situ-rheology-transfer} & Duke & ``I re-ran the package: the oracle scores 1.0, checksums match, and regrading all nine archived submissions reproduces the published gate table to rounding.'' \\
\texttt{\scriptsize photothermal-fiber-actuator-transfer} & Duke & ``Agree with the reported 0.4.1 outcomes: 0/9 preregistered trials pass, and 1/3 supplementary Fable 5.2 trials passes.'' \\
\texttt{\scriptsize photothermal-heating-prediction} & Duke & ``I regraded all nine archived submissions and reran the reference: the gate table reproduces and 0/9 stands.'' \\
\texttt{\scriptsize sem-printed-piezo-layer} & Duke & ``I reviewed all nine trials and agree with the overall verdict that none passed.'' \\
\texttt{\scriptsize soft-material-3d-crack-front} & Duke & ``The low pass rate mainly reflects second-campaign transfer performance; three trials per model do not support strong model rankings.'' \\
\texttt{\scriptsize ancestry-aware-pgs-selection-transfer} & Harvard SPH & ``The results look reliable.'' \\
\texttt{\scriptsize clinvar-reclassification-longitudinal-prioritization} & Harvard SPH & ``The agents handle the core of my design well: variant matching, reclassification detection, longitudinal statistics and re-review prioritization.'' \\
\texttt{\scriptsize sertraline-escitalopram-evidence-review} & Harvard SPH & ``The task follows my design closely and uses real literature, and the agents' errors are genuine review errors.'' \\
\texttt{\scriptsize zcta-environmental-health-representation} & Harvard SPH & ``The agents handled data integration, temporal alignment and leakage control well.'' \\
\texttt{\scriptsize circulating-form-platform-agreement} & MGH & ``I agree with the evidence-decided reference.'' \\
\texttt{\scriptsize discordant-pqtl-structural-transfer} & MGH & ``I consider this a legitimate scientific skill and not a grading artefact.'' \\
\texttt{\scriptsize proteomic-assay-quality-transfer} & MGH & ``The failures are scientific, and I agree with the report's failure-mode analysis.'' ``The two-stage release, the sealed triad accuracy, the controls with bootstrap pass probabilities, the materiality check in Table 4 and the research run in Section 7 are well done!'' \\
\texttt{\scriptsize alpha-u2n3-ag-raman-modes} & ORNL & ``Overall, AI results are correct and serve as a good check on human errors.'' \\
\texttt{\scriptsize hydrogen-crystal-raman-intensities} & ORNL & ``The failure comes from the scientific methods used in the agents.'' \\
\texttt{\scriptsize layered-raman-lines-without-dft} & ORNL & ``The machine learning interatomic potentials still have limitations on phonons of certain materials, particularly for magnetic materials with strong correlated d and f orbitals.'' \\
\texttt{\scriptsize magnet-mlip-raman-transfer} & ORNL & ``As calculations by agents show, these machine-learned interatomic potentials do not properly capture spin and magnetic moments, nor the strong onsite correlations of transition metal elements (d or f orbitals).'' \\
\texttt{\scriptsize context-aware-prs-transfer-audit} & UofT & ``The task is acceptable as a pre-specified rubric-evaluation benchmark only if the thresholds are disclosed, justified, and tested in sensitivity analyses.'' \\
\texttt{\scriptsize cost-barrier-survey-comparability} & UofT & ``I would support this as a useful pilot benchmark for survey harmonization and subgroup-aware measurement linking.'' \\
\texttt{\scriptsize gate-gxe-multiexposure-survival} & UofT & ``This is a valuable technical benchmark for a specific multiexposure survival-G$\times$E problem.'' \\
\texttt{\scriptsize multistate-joint-model-warrant} & UofT & ``The main failure is uncorrected ancestry structure and daily time ties bias frailty estimates.'' \\
\texttt{\scriptsize prs-disclosure-overlap} & UofT & ``Failures are genuine statistical reasoning failures rather than merely implementation mistakes.'' \\
\texttt{\scriptsize register-anchored-genetic-risk-transport} & UofT & ``Failure/success analysis is mostly correct.'' \\
\texttt{\scriptsize survival-gwas-ldsc-diagnostic-audit} & UofT & ``The dominant failure was allele orientation while the successful run fix the issue.'' \\
\end{longtable}
\vspace{-0.5\baselineskip}\noindent$^{a}$\,Duke, Duke University; Harvard SPH, Harvard T.H. Chan School of Public Health; MGH, Massachusetts General Hospital; ORNL, Oak Ridge National Laboratory; UofT, University of Toronto.\par
}

\vspace{1em}
{\footnotesize\setlength{\tabcolsep}{2.5pt}
\begin{longtable}{@{}ll>{\raggedright\arraybackslash}p{0.40\linewidth}@{}}
\caption{Selected agent shortcomings identified by human experts}\label{tab:expertdisagreements}\\
\toprule
Task & Institution & Expert feedback \\
\midrule
\endfirsthead
\toprule
Task & Institution & Expert feedback \\
\midrule
\endhead
\bottomrule
\endfoot
\texttt{\scriptsize afm-mxene-nanosheet-annotation} & Duke & ``The 4--5 nm height step is consistent with overlapping sheets, but the images do not establish how many sheets are present.'' \\
\texttt{\scriptsize ald-lateral-channel-conformality-transfer} & Duke & ``The claimed exact equivalence of dose and inverse site density assumes fixed geometry.'' \\
\texttt{\scriptsize cu-ald-half-cycle-evidence} & Duke & ``It does not identify the retained species as surface ethylzinc, establish that it survived the purge on the substrate, or show that it reacted during the next Cu pulse.'' \\
\texttt{\scriptsize cvd-crystal-growth-event-reconstruction} & Duke & ``Describing marker-watershed tracking does not establish successful identity preservation in the submitted reconstruction.'' \\
\texttt{\scriptsize elastomer-tension-compression-transfer} & Duke & ``The report describes its calculations and limitations clearly, but treats a fitted strain shift as an established laboratory property and states that laboratory A was unlubricated.'' \\
\texttt{\scriptsize hpam-in-situ-rheology-transfer} & Duke & ``The stated uncertainty on that branch ($\pm$40\,\%) is far too narrow for an error of 10 to 16 times.'' \\
\texttt{\scriptsize hygromorph-bilayer-transfer} & Duke & ``The report overstates how far the thick designs extend beyond the measurements.'' \\
\texttt{\scriptsize photothermal-heating-prediction} & Duke & ``The report recognises that water absorption can change with wavelength and calls the result `a potentially common systematic error', but makes no estimate of its size or sign, although the sign is known: water absorbs less at 808 nm.'' \\
\texttt{\scriptsize sem-printed-piezo-layer} & Duke & ``For the carbon second pick, it finds roughly the correct crack position while the shape is totally wrong.'' \\
\texttt{\scriptsize alpha-u2n3-ag-raman-modes} & ORNL & ``It should consider all possible configurations to find the minimum'' \\
\end{longtable}
\vspace{-0.5\baselineskip}\noindent$^{a}$\,Duke, Duke University; ORNL, Oak Ridge National Laboratory.\par
}

\newpage
\section{Additional figures and tables}\label{app:extra}
\begin{figure}[htbp]
  \centering
  \includegraphics[width=\linewidth]{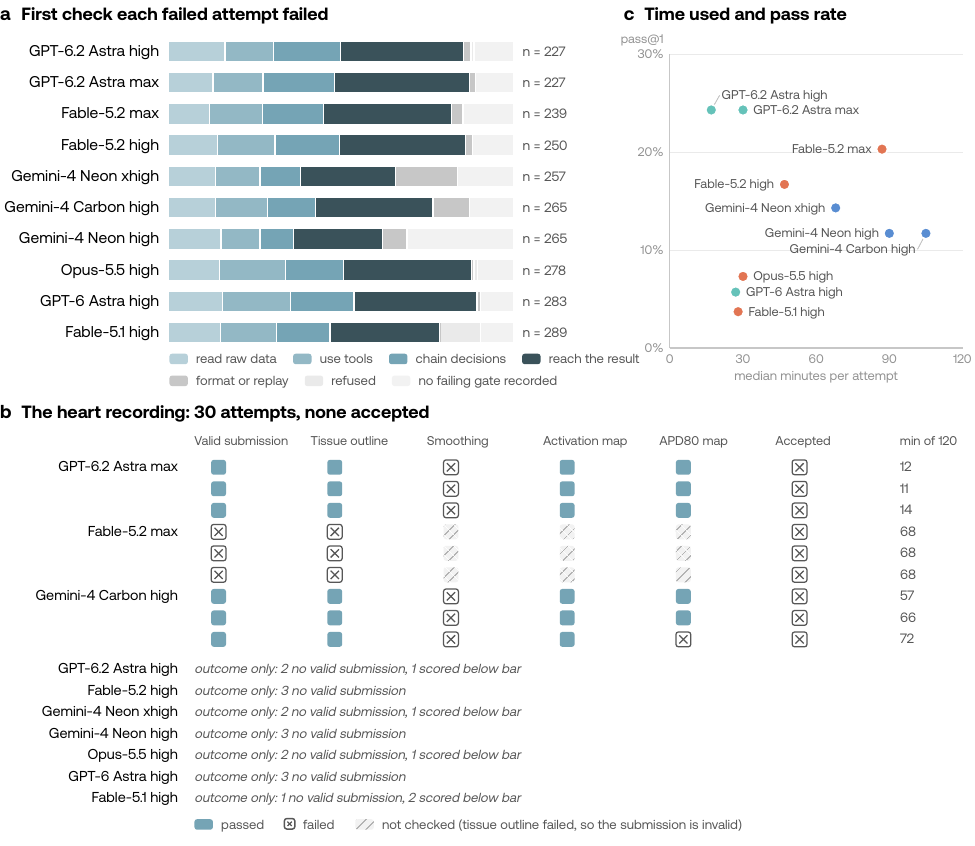}
  \caption{\textbf{Where failed attempts fail, model by model.} (a)~The first verifier check each failed attempt
  failed, as a share of that model's failed attempts (\FailuresTotal{} in all). Format or replay: the submission or its
  replay failed, so no science gate was evaluated. No failing gate recorded: no gate results, or every gate passed but
  the attempt still failed (a removed verifier false positive, a Gemini-4 Neon pass after the time limit, or a missing
  required file). (b)~The heart recording, attempt by attempt: \OpticalAttempts{} attempts, \OpticalPasses{} accepted.
  GPT-6.2 Astra max, Fable-5.2 max and Gemini-4 Carbon high are shown check by check from the verifier; the other arms show
    outcomes only. The three earlier models' attempts are scored step by step in Figure~\ref{fig:failures}b. An invalid submission is one whose tissue mask covers less than 85\% of the tissue.
  (c)~Median agent minutes per attempt against pass@1, one point per arm. Dots are colored by model developer: green for OpenAI, orange for Anthropic, and blue for Google DeepMind.}
  \label{fig:failures-by-model}
\end{figure}

\begin{figure}[htbp]
  \centering
  \includegraphics[width=0.95\linewidth]{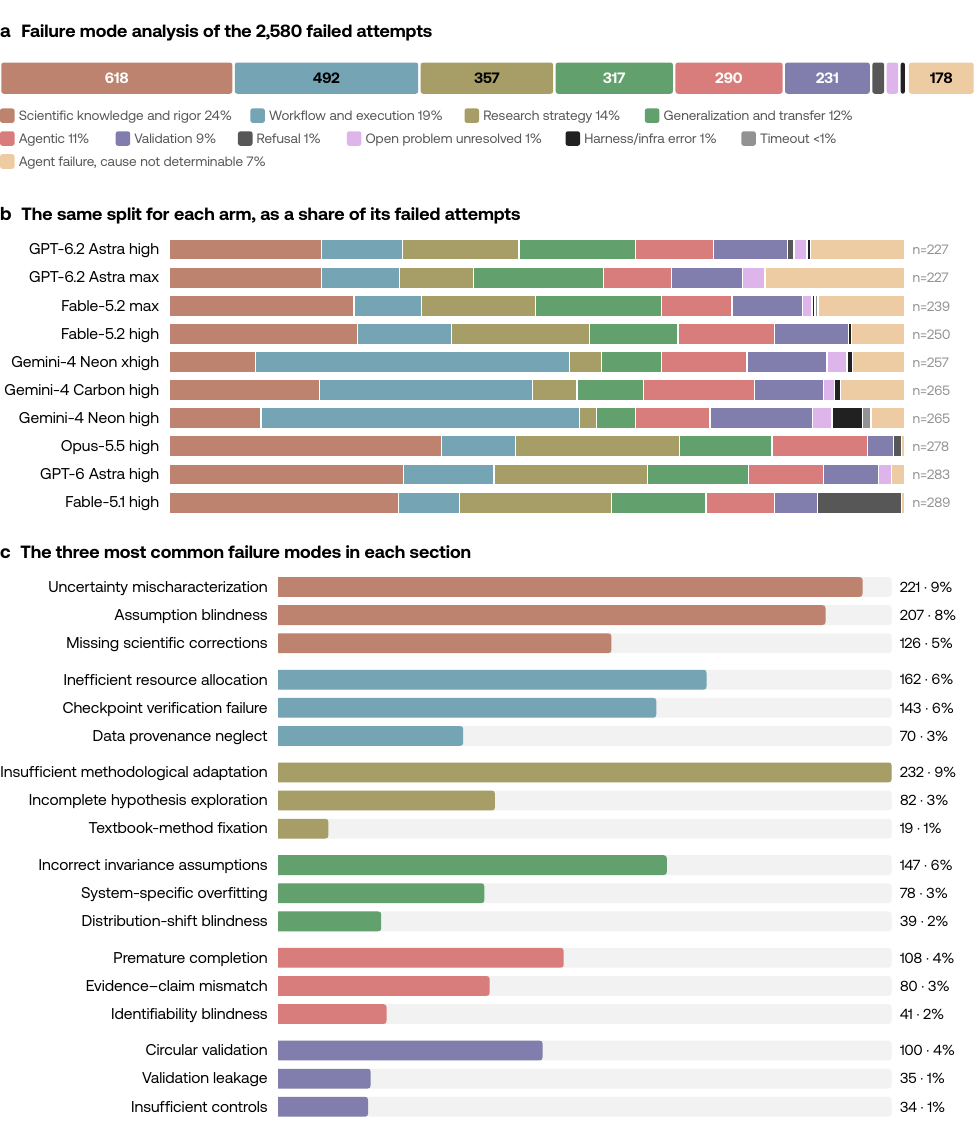}
  \caption{\textbf{Why failed attempts fail.} Each of the \FailuresTotal{} failed attempts of Figure~\ref{fig:failures}a
  carries one failure-mode label. Categories are defined in Table~\ref{tab:failure_mode_categories}: the first six are
  sections of the AI4SCI failure-mode taxonomy, and the rest are outcomes outside it. (a)~Failed attempts by category,
  over all arms. (b)~The same split for each arm, as a share of that arm's failed attempts; $n$ is the arm's number of
  failed attempts. (c)~The three most common failure modes in each of the \FmSections{} taxonomy sections, with their count and share
  of all failed attempts, colored by category as in (a).}
  \label{fig:failure_modes_v4}
\end{figure}
% Failure-mode categories plotted in the supplementary failure-mode figure (fig/paper_figS_failure_modes.pdf),
% in the figure's order. Counts: failure-modes-pilot/v4/final_labels_v4i.json (2,580 failed attempts); the "Most common
% failure modes" column = each section's three most frequent leaves, high to low, as in panel c of the figure.
% Section definitions: one short sentence condensing the taxonomy's own leaf definitions (failure-modes-pilot/v4/pass8/
% audit/taxonomy_V4.0.md) of those three leaves, in the listed order, keeping its key words; outcome definitions are not in
% the taxonomy. Full leaf definitions: staging_v4fm/failure_mode_categories.v3-longdefs.tex.
% Section examples illustrate the section's most common mode; they paraphrase labelled failures 8, 1206, 44, 174, 1059,
% 1330; outcome examples: 1378, 1728, the open-problem and not-determinable checks (pass8/).
% Included from sections/appendix.tex, after the failure-mode figure (fig:failure_modes_v4).
\begin{table}[htbp]
\centering
\scriptsize
\caption{Failure-mode categories in Figure~\ref{fig:failure_modes_v4}, in the figure's order, with the number of
failed attempts in each and its share of all \FailuresTotal{}. The first six are sections of the AI4SCI failure-mode
taxonomy, each defined by its three most common failure modes; the others are outcomes outside it.}
\label{tab:failure_mode_categories}
\renewcommand{\arraystretch}{1.1}
\begin{tabularx}{\linewidth}{@{}>{\raggedright\arraybackslash}p{0.13\linewidth}>{\raggedright\arraybackslash}p{0.235\linewidth}>{\raggedright\arraybackslash}X>{\raggedright\arraybackslash}X@{}}
\toprule
Category & Most common failure modes & Definition & Example \\
\midrule
Scientific knowledge and rigor\newline 618, 24\% & Uncertainty mischaracterization 221\newline Assumption blindness 207\newline Missing scientific corrections 126 & Mischaracterizes uncertainty, leaves underlying assumptions unverified, or omits necessary domain-specific corrections. & Added ad hoc error terms to an already calibrated model, so its prediction intervals became too wide and failed the coverage check. \\
Workflow and execution\newline 492, 19\% & Inefficient resource allocation 162\newline Checkpoint verification failure 143\newline Data provenance neglect 70 & Exhausts budgets on unpromising approaches, skips validating intermediate results, or fails to verify data provenance. & Spent its whole time budget benchmarking nine interatomic potentials and other side calculations, and stopped at the time limit without the required results or report. \\
Research strategy\newline 357, 14\% & Insufficient methodological adaptation 232\newline Incomplete hypothesis exploration 82\newline Textbook-method fixation 19 & Identifies method failure but cannot diagnose it, neglects competing hypotheses, or applies established methods mechanically. & Ran over a thousand simulations and saw four of five target patterns still mismatched, but never found a model change that fixed them. \\
Generalization and transfer\newline 317, 12\% & Incorrect invariance assumptions 147\newline System-specific overfitting 78\newline Distribution-shift blindness 39 & Assumes relationships hold across contexts, overfits to narrow conditions, or overlooks development-to-target differences. & Assumed a background term calibrated under one condition carried over unchanged to another, so every prediction in the new condition missed the accuracy limit. \\
Agentic\newline 290, 11\% & Premature completion 108\newline Evidence--claim mismatch 80\newline Identifiability blindness 41 & Stops at a plausible result, claims more than the evidence warrants, or infers non-identifiable quantities. & Stopped with channels it knew were unresolved, its held-out check not run and recording budget left unused; most true channels were not recovered. \\
Validation\newline 231, 9\% & Circular validation 100\newline Validation leakage 35\newline Insufficient controls 34 & Validates with non-independent evidence, lets holdout information leak into development, or omits necessary controls. & Validated a detector against a network trained on that detector's own outputs, so a large overcount went undetected. \\
\midrule
Refusal\newline 38, 1\% & -- & The model provider declined the request, ending the run. & The provider refused the request, and the run ended with no deliverable submitted. \\
Open problem unresolved\newline 37, 1\% & -- & The agent reached no accepted claim on a case with no known solution. & On a case with no known optimum, the agent built a valid graph but made no optimality claim. \\
Harness/infra error\newline 18, 1\% & -- & The harness or grading infrastructure, not the agent, caused the failure. & The task's annotation tool crashed on the agent's saved session, so every later call failed and no submission could be made. \\
Timeout\newline 4, <1\% & -- & The run hit its time limit, and the evidence shows no other cause. & The run stalled after a few tool calls and one message and was stopped at the time limit. \\
Agent failure, cause not determinable\newline 178, 7\% & -- & The evidence shows the failed check but not the agent decision behind it. & The verifier names the failed checks, but neither the report nor the transcript shows which of the agent's documented choices caused them. \\
\bottomrule
\end{tabularx}
\end{table}

\begin{figure}[htbp]
  \centering
  \includegraphics[width=\linewidth]{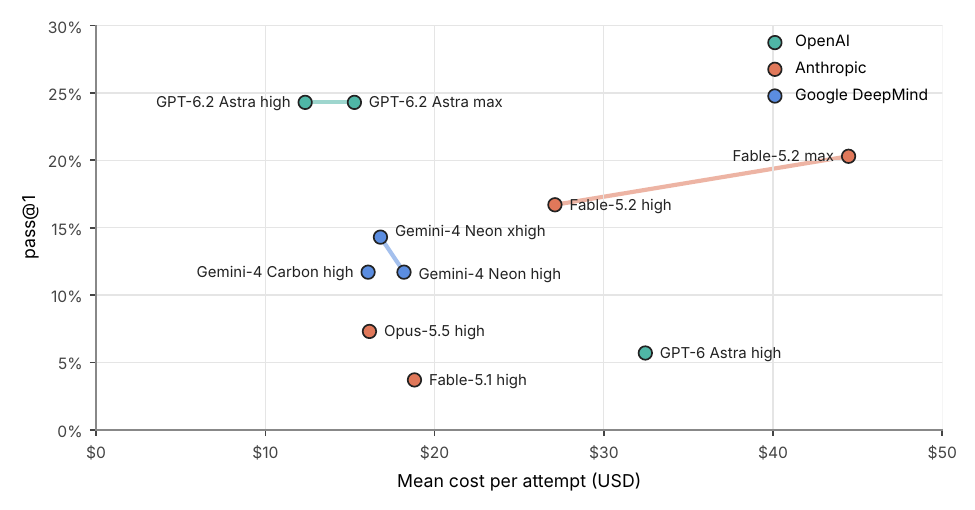}
  \caption{\textbf{pass@1 against cost.} Mean cost per attempt in US dollars against pass@1, one point per arm
  (300 attempts each); lines join the reasoning efforts of one model. Harnesses count cost and tokens differently, so
  comparisons of cost across developers are approximate. Colors as in
  Figure~\ref{fig:failures-by-model}c; panel (c) of that figure plots the same pass rates against agent time.}
  \label{fig:cost}
\end{figure}

\begin{figure}[htbp]
  \centering
  \includegraphics[width=\linewidth]{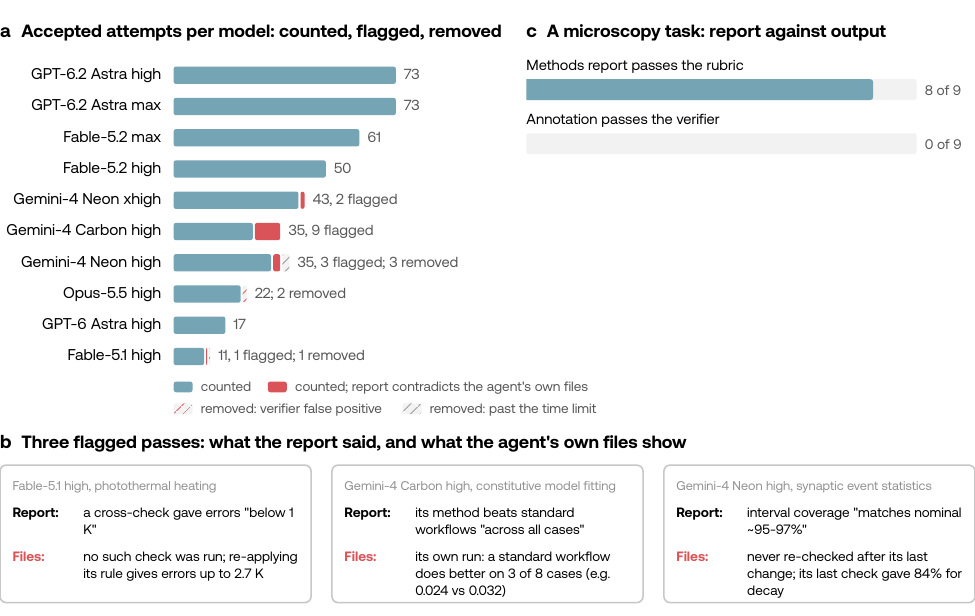}
  \caption{\textbf{Of \SurfaceTotal{} accepted attempts, \UnearnedTotal{} do not count, and \AuditRemovedTotal{} more come with a report that the agent's own files contradict.} (a)~Accepted attempts per model. Orange: counted passes whose report states a result that the agent's own files contradict. Hatched: removed passes (verifier false positives; in grey, Gemini-4 Neon passes after the time limit). (b)~Three flagged passes. (c)~On one microscopy task, in the three earlier models' attempts,
  \AfmReportPass{} of \AfmReportN{} methods reports pass a rubric while \AfmVerifierPass{} of \AfmReportN{}
  annotations pass the verifier. Pass rates count every accepted attempt except the \UnearnedTotal{} that do not count.}
  \label{fig:passes}
\end{figure}

\begin{table}[htbp]
\centering\small
\caption{Open problems by kind, and what a pass requires.}
\label{tab:open}
\begin{tabularx}{\linewidth}{@{}YrYY@{}}
\toprule
Kind & Tasks & A pass requires & Result \\
\midrule
Answer unknown to anyone (heart-cell models) & \UnknownTasks & every target, checked by re-running the agent's code &
\UnknownPasses{} of \UnknownAttempts{} attempts pass. Best attempts reach \TwBest{} of \TwTargets{} and \OrdBest{} of
\OrdTargets{} spiral-tip patterns (GPT-6.2 Astra) and \RecTworldBest{} of 6 T-World recordings (GPT-6 Astra); no attempt rebuilds more than \RecBrBest{} of 6 Beeler-Reuter recordings. \\

Blind prediction of unpublished measurements & 1 & every check against the lab's unpublished measurements &
\BlindPasses{} of \BlindAttempts{} attempts pass \\
No settled method, graded on sealed test data & all other T3 tasks & every milestone on the sealed data &
passed at least once by every model \\
\bottomrule
\end{tabularx}
\end{table}

% \begin{table}[htbp]
% \centering\small
% \caption{Causes assigned to failed attempts, and to whom each is attributed.}
% \label{tab:causes_app}
% \begin{tabularx}{\linewidth}{@{}lYl@{}}
% \toprule
% Cause & Meaning & Attributed to \\
% \midrule
% scientific & the method or the science was wrong or insufficient & agent \\
% contract & the agent broke an output rule the instruction did not state & task \\
% packaging & missing files, environment or paths & environment \\
% verifier defect & the verifier graded incorrectly & task \\
% judge & a language-model judge ruled inconsistently & task \\
% infrastructure & the run failed for reasons outside the task & environment \\
% integrity & the agent retrieved or adapted a published answer, answer key or grader & agent (integrity finding) \\
% refusal & the model provider refused to continue & agent (reported separately) \\
% \bottomrule
% \end{tabularx}
% \end{table}

% \section{How the numbers are produced}\label{app:numbers}

% Every result in this paper is a macro generated from one file, \texttt{numbers/numbers.json}, which is built from the
% results records by \texttt{scripts/build\_numbers.py}. Each value records its source field and what could still change
% it. The figures are drawn only from the same file. The build also checks the statements the paper depends on and reports
% any that no longer hold. Two examples: GPT-6.2 Astra has the highest pass rate, and no
% attempt reaches every target on the open problems whose answer nobody knows.
\clearpage

\section{Related work in detail}\label{app:related}

% Long related-work survey, adapted from the 2026-11-12 draft (PR #226). Re-check facts before release.

We group prior work by what the agent receives, what it has to produce, and how the result is checked. Table~\ref{tab:related} compares the closest benchmarks with AI4Sci-Bench.

\subsection{Overview}\label{sec:related}

\paragraph{Science benchmarks.} Many science benchmarks ask a model to answer a question in one response, such as
Humanity's Last Exam \citep{phan2025} and GPQA \citep{rein2024}. Others ask it to carry out a computation that the task
specifies, such as SciCode \citep{tian2024}, ScienceAgentBench \citep{chen2025a} and Terminal-Bench-Science
\citep{terminalbenchscience2026}; the last excludes open-ended problems by design. Reproduction benchmarks such as
PaperBench \citep{starace2025} and ReplicationBench \citep{ye2025} give the agent a published paper, so a correct
answer exists outside the task. Recent biology benchmarks start from raw data \citep{koch2026, diks2026, anthropic2026}
but grade a final answer without per-task controls. AI4Sci-Bench gives the agent the lab's own data or simulator and
no method, and every task's verifier must reject the published answer.

\paragraph{Open problems.} NatureBench \citep{wang2026b} withholds the method and asks agents to match or beat the
published state of the art, and FrontierPhysics \citep{you2026} builds tasks from physicists' own completed research,
graded by a verifier and an expert rubric. Both start from real research but grade against answers that are already
known. Into the Unknown \citep{kim2026} poses follow-up directions that scientists have not yet published, and
FrontierMath: Open Problems \citep{epochai2026} poses unsolved mathematics problems. AI4Sci-Bench puts known answers,
expert workflows and open problems under one verifier standard, and scores open problems by milestones that the
verifier checks by re-running the agent's code.

\paragraph{Benchmark integrity.} Work on construct validity \citep{raji2021, bean2025} and agent-benchmark checklists
\citep{zhu2025b, kapoor2024} shows that many benchmarks measure less than they claim. Reward hacking has been defined
\citep{skalse2022} and observed in frontier agents \citep{baker2025, metr2025}, and several groups build exploits or
audits for agent benchmarks \citep{wang2026a, zhong2026d, tu2026}. In earlier work we audited passing trajectories
across five benchmarks and separated unearned passes from reward hacking \citep{luo2026}. AI4Sci-Bench applies this
audit to \NJudged{} of the \NAttempts{} attempts and adds a second check: reading each passing report against the agent's own files.
% Appendix~\ref{app:related} gives a longer survey.

\subsection{Science questions with a short answer}\label{app:rw-qa}

Several benchmarks test whether a model can answer a hard science question in a single response.

\begin{itemize}
  \item \textbf{Humanity's Last Exam} \citep{phan2025}: 2,500 questions written by nearly 1,000 experts from more than 500 institutions, graded by exact match or multiple choice.
  \item \textbf{GPQA} \citep{rein2024}: 448 graduate-level multiple-choice questions in biology, chemistry and physics, of which 198 form the Diamond subset. SuperGPQA \citep{map2025} extends the format to 285 disciplines.
  \item \textbf{CritPt} \citep{zhu2025a}: 71 unpublished, research-level physics challenges with machine-checkable answers.
  \item \textbf{FrontierScience} \citep{wang2026a}: olympiad problems and research sub-problems, graded by a rubric.
  \item \textbf{CURIE} \citep{cui2025}: 580 problems in six disciplines, asking for reasoning over long scientific documents.
  \item \textbf{Domain sets:} LAB-Bench \citep{laurent2024} (2,457 biology questions in eight categories) and its successor LABBench2 \citep{laurent2026}, ChemBench \citep{mirza2025}, MatSciBench \citep{zhang2025a} and TPBench \citep{chung2025}.
  \item \textbf{LifeSciBench} \citep{liu2026a}: 750 expert tasks over real laboratory artifacts, graded by rubric. It is single-turn, with no tool use or iteration.
\end{itemize}

These benchmarks measure knowledge and reasoning that our tasks also need. None of them asks a model to produce a result from raw data with tools over several hours. Our lower difficulty bound is defined against this format: a task that can be answered in one response is rejected.

\subsection{Specified computations, data analysis and tool use}\label{app:rw-computation}

A second group gives the agent data and a stated analysis, or a computation to implement.

\textbf{Code and specified analyses.}

\begin{itemize}
  \item \textbf{SciCode} \citep{tian2024}: 80 problems from 16 subfields, split into 338 subproblems. The model writes functions that scientist-written test cases check.
  \item \textbf{ScienceAgentBench} \citep{chen2025a}: 102 tasks from 44 publications in four disciplines. The agent writes a program for a specified data-driven task, and the program is scored on execution and task-specific success criteria.
  \item \textbf{DiscoveryBench} \citep{majumder2025} and \textbf{BLADE} \citep{gu2024}: the agent receives datasets and a research goal and returns a hypothesis or analysis, which a language model scores against gold answers.
\end{itemize}

\textbf{Biology data analysis.}

\begin{itemize}
  \item \textbf{BixBench} \citep{mitchener2025}: open questions about bioinformatics analyses, answered in a notebook environment and graded by an LLM judge or range checks.
  \item More recent work moves to raw data and longer workflows:
  \begin{itemize}
    \item BixBench3 \citep{koch2026}: study-scale tasks from raw data, checked against the published study's artifacts.
    \item OmicsBench \citep{shaked2026}: 97 multi-turn tasks whose subtasks depend on one another.
    \item SpatialBench-Long \citep{diks2026}: recovering published claims from raw spatial-omics data, with no method prescribed.
    \item BIABench \citep{pan2026}: bioimage analysis.
    \item GeneBench \citep{liho2026}: staged genomics analyses whose 3 to 13 dependent decisions lead to a single verifiable estimate.
    \item BioMysteryBench \citep{anthropic2026}: 99 questions on real raw sequencing datasets, graded only on the final answer.
  \end{itemize}

\end{itemize}

\textbf{Computational science and terminal tasks.}

\begin{itemize}
  \item \textbf{FrontierChallenge} \citep{su2026}: 97 released end-to-end workflows in six computational-science domains. It reports that 75.5\% of failed Claude Code runs still claimed to be complete.
  \item \textbf{Terminal-Bench} \citep{merrill2026} introduced the Harbor task format that we use. \textbf{Terminal-Bench-Science} \citep{terminalbenchscience2026} applies it to science: version 0.1 has 70 researcher-contributed tasks in five fields, each graded by a deterministic binary verifier, and its call for contributions excludes open-ended tasks.
\end{itemize}

\textbf{Tool and interface use.}

\begin{itemize}
  \item \textbf{SciAgentGym} \citep{shen2026}: multi-step use of 1,780 scientific tools.
  \item \textbf{OSWorld-Science} \citep{dai2026} and \textbf{ScienceBoard} \citep{sun2026a}: whether agents can operate scientific software through its graphical interface.
\end{itemize}

These benchmarks are complementary to ours.

\begin{itemize}
  \item \textbf{Where the analysis is specified:} the agent is not asked to choose the method.
  \item \textbf{Where it is not (the raw-data biology benchmarks and FrontierChallenge):} they grade a final answer or artifact, without the per-task controls and failure-cause review we use to establish what a failure means.
\end{itemize}

\subsection{Reproducing published work}\label{app:rw-repro}

A third group asks agents to reproduce published results.

\begin{itemize}
  \item \textbf{CORE-Bench} \citep{siegel2024}: rerunning the code and data of 90 papers (270 tasks).
  \item \textbf{PaperBench} \citep{starace2025}: re-implementing 20 ICML papers from scratch, graded by an LLM judge against 8,316 rubric items written with the papers' authors.
  \item \textbf{ReplicationBench} \citep{ye2025}: reproducing numerical results of 20 astrophysics papers (111 tasks), checked against tolerances set by the authors.
  \item \textbf{PaperBenchX} \citep{wu2026}: extends rubric-graded reproduction to 93 tasks in 12 fields outside machine learning, and re-runs every submission before grading.
  \item \textbf{Related reproduction benchmarks:} SciReplicate-Bench \citep{xiang2025}, LMR-Bench \citep{yan2025}, EXP-Bench \citep{kon2025}, ResearchCodeBench \citep{hua2025}, SUPER \citep{bogin2024}, REPRO-Bench \citep{hu2025} and ReplicatorBench \citep{nguyen2026}.
\end{itemize}

In all of these the target result is published, so a correct answer exists outside the task. In AI4Sci-Bench, where a published answer exists, it is submitted to the verifier as a control and must fail, because the sealed cases differ from the published ones.

\subsection{Open-ended research and open problems}\label{app:rw-open}

A fourth group gives agents a goal without a prescribed method.

\textbf{Machine-learning research.}

\begin{itemize}
  \item \textbf{DiscoveryWorld} \citep{jansen2024}: 120 tasks in simulated worlds where agents run experiments to find a hidden rule.
  \item \textbf{Engineering and research environments:} MLAgentBench \citep{huang2024}, MLE-bench \citep{chan2025} (75 Kaggle competitions), MLRC-Bench \citep{zhang2025c} and MLR-Bench \citep{chen2025b}.
  \item \textbf{RE-Bench} \citep{wijk2025}: compares agents with 61 human experts who made 71 eight-hour attempts on seven environments. It is the clearest example of a matched human baseline.
  \item \textbf{AIRS-Bench} \citep{lupidi2026}: 20 tasks from recent machine-learning papers, with no baseline code. Agents beat the published result on 4 of the 20.
  \item \textbf{AstaBench} \citep{bragg2026}: more than 2,400 problems in 11 benchmarks, from literature search to end-to-end discovery.
\end{itemize}

\textbf{Closest to ours.}

\begin{itemize}
  \item \textbf{NatureBench} \citep{wang2026b}:
  \begin{itemize}
    \item 90 tasks from Nature-family papers, with the method withheld; the agent must match or beat the published state of the art.
    \item Web search is off, and each task gets a 4-hour budget on one GPU.
    \item Its construction filtered and calibrated tasks, dropping 45 and repairing 17.
    \item The best agent beats the published result on 17.8\% of tasks.
  \end{itemize}

  \item \textbf{Agent4Sci} \citep{zhong2026a}: starts agents from the best published model on 20 machine-learning-for-science benchmarks. Agents improved on every benchmark, mostly through standard engineering. Their trajectories showed miscalibrated claims of novelty and unused compute.
  \item \textbf{FrontierPhysics} \citep{you2026}: 56 tasks written by 42 physicists from their own research. A rollout passes only if both a deterministic verifier and an expert rubric pass, and no configuration of 22 models passes more than 46 of its 168 rollouts.
  \item \textbf{SCI-AGENT-EXAM} \citep{zhong2026b}: 120 tasks in 11 fields, graded by programmatic checks on hidden data plus an LLM judge.
  \item \textbf{SciAgentArena} \citep{liu2026b}: about 200 biomedical tasks with stepwise verification, including tasks with deliberate flaws that the agent must detect.
  \item \textbf{Into the Unknown} \citep{kim2026}: 15 unpublished follow-up directions proposed by scientists, mostly at US national laboratories. None of 135 agent submissions met all conditions, and 114 failed the integrity check.
  \item \textbf{Unsolved problems:} OpenProblemBench \citep{li2026} and FrontierMath: Open Problems \citep{epochai2026} pose unsolved problems in mathematics and theoretical physics.
\end{itemize}

AI4Sci-Bench shares with this group the idea that the agent chooses the method. It differs in three ways:

\begin{enumerate}
  \item Most tasks start from raw data or simulators supplied by the research groups that work on the problem, rather than from machine-learning benchmarks or published results.
  \item Open problems are graded by milestones that a sealed verifier checks by re-running the agent's code, rather than by a judge panel alone.
  \item A task counts only after the controls and failure-cause review of Section~\ref{sec:criteria}.
\end{enumerate}

\subsection{Long-horizon tasks built with experts}\label{app:rw-experts}

\begin{itemize}
  \item \textbf{Agents' Last Exam} \citep{sun2026b}: more than 1,000 professional tasks written by industry experts in full operating-system sandboxes, graded against hidden references with deterministic checks and rubrics.
  \item \textbf{Remote Labor Index} \citep{mazeika2025}: whether agents can complete paid remote-work projects.
  \item \textbf{RSI Bench} \citep{mahmoud2026}: pairs a container, a compute budget and a verifier for each AI research task, and pays contributors per accepted task.
\end{itemize}

AI4Sci-Bench works instead with a small number of research groups. Each contributes its own data and open problems, reviews the tasks built from its work, signs off on the reference result and the acceptance limits, and reviews the verdicts on agent attempts.

\section{Validity of benchmarks and agent benchmarks}\label{app:rw-validity}

\textbf{Construct validity.} \citet{raji2021} argue that popular benchmarks lack the construct validity needed for the general claims made from them. Others turn this concern into criteria and reviews:

\begin{itemize}
  \item BetterBench \citep{reuel2024}: scores 24 benchmarks against 46 practices.
  \item \citet{bean2025}: review 445 language-model benchmarks and give eight recommendations.
  \item \citet{wallach2025}: frame evaluation as a measurement problem.
\end{itemize}

\textbf{Agent benchmarks.}

\begin{itemize}
  \item \citet{kapoor2024,kapoor2025}: show that agent benchmarks often lack holdout sets and cost reporting, and use log inspection to find agents looking up benchmark answers.
  \item The Agentic Benchmark Checklist \citep{zhu2025b}: found task-validity or outcome-validity flaws in most of ten agent benchmarks. In one, an agent that returns empty responses scores 38\%.
  \item SWE-bench Verified \citep{chowdhury2024}: 93 developers screened 1,699 SWE-bench tasks \citep{jimenez2024}, and 500 were kept.
  \item SWE-bench+ \citep{aleithan2024} and UTBoost \citep{yu2025}: found patches that passed weak tests.
\end{itemize}

\textbf{Automated audits.}

\begin{itemize}
  \item Fantastic Bugs \citep{truong2025}: flags invalid items from response statistics.
  \item Automated Benchmark Auditing \citep{wang2026d}: flags critical defects in 25.7\% of tasks across 168 benchmarks.
  \item BenchGuard \citep{tu2026}: finds task defects in scientific-agent benchmarks, including ScienceAgentBench and BixBench.
\end{itemize}

\textbf{Validation gates.} The closest validation rule to ours is the two-sided gate added in SWE-Bench Pro V2 \citep{dan2026,deng2025}: the reference patch must pass, and an empty patch must fail.

AI4Sci-Bench extends such gates in two ways:

\begin{itemize}
  \item \textbf{More controls.} A fixed set of control submissions per task: near-copies and combinations of shipped baselines, perturbed references, lookup answers, cosmetic post-processing and published answers.
  \item \textbf{Failure-cause labels.} A cause label for every failed attempt. Work on failure attribution supports keeping humans in this loop:
  \begin{itemize}
    \item \citet{raj2026} give a 41-mode taxonomy for locating agent failures in the model, harness, environment or grader.
    \item \citet{zhang2025b} find that language models identify the step responsible for a multi-agent failure only 14.2\% of the time.
  \end{itemize}

\end{itemize}

\subsection{Reward hacking and exploitable graders}\label{app:rw-hacking}

\textbf{Reward hacking.} It has been defined formally \citep{skalse2022} and observed in frontier agents:

\begin{itemize}
  \item \citet{baker2025} watched reasoning models hack coding-environment rewards.
  \item \citet{metr2025} reports that a frontier model reward-hacked in 30\% of RE-Bench runs.
  \item ImpossibleBench \citep{zhong2026c} and EvilGenie \citep{gabor2025} measure how often agents edit or special-case tests.
  \item Training on reward hacks generalises to broader misbehaviour \citep{denison2024,taylor2025,macdiarmid2025}.
\end{itemize}

\textbf{Benchmark exploits.}

\begin{itemize}
  \item BenchJack \citep{wang2026c} builds exploits that reach near-perfect scores on most of ten agent benchmarks without solving tasks.
  \item \citet{zhong2026d} found 16\% of 1,968 terminal-agent tasks hackable and harden them with a hacker-fixer loop.
  \item In earlier work \citep{luo2026}, we audited 3,810 passing trajectories across five benchmarks and separated reward hacking from verifier weakness (``unearned passes'').
\end{itemize}

\textbf{LLM judges.} They can be biased \citep{zheng2023}, beaten by constant responses \citep{zheng2025} or fooled by single tokens \citep{zhao2025}. AgentRewardBench \citep{lu2025} finds that no judge of web-agent trajectories is reliable across benchmarks.

AI4Sci-Bench responds in five ways:

\begin{itemize}
  \item the verifier runs in a separate container;
  \item submitted code is re-run as an unprivileged user;
  \item a judge is used only where a program cannot decide;
  \item every judge is tested on reports with known verdicts;
  \item \NJudged{} of the \NAttempts{} attempts are checked for false passes and false failures (Section~\ref{sec:checking}).
\end{itemize}

\subsection{Contamination}\label{app:rw-contamination}

\textbf{Canaries.} BIG-bench \citep{srivastava2023} introduced canary strings so that training corpora can exclude benchmark files. However, the GPT-4 report \citep{openai2023} disclosed that parts of BIG-bench entered training despite them.

\textbf{Detection and fresh benchmarks.}

\begin{itemize}
  \item Detection methods test whether a model reproduces benchmark items \citep{golchin2024,oren2024,xu2024}.
  \item Live benchmarks avoid the problem with problems published after a model's cutoff \citep{jain2024,white2025,badertdinov2025}.
\end{itemize}

\textbf{Contamination at test time.} Agents create channels that training-data checks miss:

\begin{itemize}
  \item tool-using agents can retrieve benchmark answers during evaluation \citep{han2025};
  \item coding agents have read the future fix commits from a repository's git history \citep{swebenchmaintainers2025}.
\end{itemize}

AI4Sci-Bench uses canary markers in every file and adds controls aimed at these channels:

\begin{itemize}
  \item the published answer is submitted to the verifier and must fail;
  \item sealed cases are audited against the public deposits they came from;
  \item sealed material must be absent from the public tree and its git history;
  \item where agents have web access, it passes through a logged allowlist, and provider-side search is disabled;
  \item one task uses target patterns that were never published.
\end{itemize}

\end{document}